\documentclass{article}

\PassOptionsToPackage{numbers, compress}{natbib}

\usepackage[main, final]{neurips_2026}

\usepackage[utf8]{inputenc} 
\usepackage[T1]{fontenc}    
\usepackage{hyperref}       
\usepackage{url}            
\usepackage{booktabs}       
\usepackage{amsfonts}       
\usepackage{amsmath}        
\usepackage{amssymb}        
\usepackage{nicefrac}       
\usepackage{microtype}      
\usepackage{xcolor}         
\usepackage{graphicx}       
\usepackage{multirow}       
\usepackage{enumitem}
\usepackage{fontawesome5}

\definecolor{darkblue}{rgb}{0, 0.08, 0.45}
\definecolor{darkred}{rgb}{0.5, 0, 0}
\definecolor{darkgreen}{rgb}{0, 0.4, 0}

\hypersetup{
    colorlinks=true,
    linkcolor=darkblue,
    citecolor=darkgreen,
    filecolor=darkblue,
    urlcolor=darkred,
}

\title{Dual-Contrastive Sparse Autoencoders Reveal Features of Musical Interpretation}

\author{%
 Jan Chen{\color[HTML]{0065BD}$^1$}\textsuperscript{*},
 Manuel Cherep{\color[HTML]{A0001D}$^2$}\textsuperscript{*},
 Pattie Maes{\color[HTML]{A0001D}$^2$},
 Nikhil Singh{\color[HTML]{00693E}$^3$} \\
 {\color[HTML]{0065BD}$^1$} Technical University of Munich,
 {\color[HTML]{A0001D}$^2$} MIT,
 {\color[HTML]{00693E}$^3$} Dartmouth College\\
 \href{https://sahaslab.com/dcsae}{\faGlobe\ \texttt{sahaslab.com/dcsae}}
}

\begin{document}

\renewcommand{\thefootnote}{*}
\footnotetext{Equal contribution.}

\maketitle

\begin{abstract}
    For decades, philosophers and musicologists have debated which features of a performance are constitutive of the work and which express how it is being interpreted. Computational evidence has been hard to assemble: audio embedding models conflate work identity with performance style, and existing interpretability tools for music generators recover flat dictionaries that mix the two. We address this gap with the dual-contrastive sparse autoencoder (DC-SAE), a two-branch sparse autoencoder that uses coarse work-level metadata to factor a frozen music transformer's residual stream into work-identity and performance-variation subspaces. Across jazz-standard, classical-work, and pop-cover corpora of Western art and popular music, and two generative music transformers (MusicGen and Magenta RealTime~2), the resulting decomposition is supported by probes and a feature gallery that surfaces musically interpretable concepts. Without performer supervision, the variation branch predicts performer labels, which on these corpora entangle musicianship with instrumentation, venue, and production. Steering generation along single variation-branch features shifts outputs toward the features' descriptions, which listeners rate as a better fit than alternatives. Together, these results indicate that generative music transformers contain a model-internal representation of musical interpretation that can be recovered, interpreted, and steered.
\end{abstract}

\section{Introduction}
\label{sec:intro}

\begin{quote}
    \textit{``Performing a Bach fugue with a choir of kazoos may, of itself (although not necessarily), make it a very bad performance \dots But it cannot, of itself, make the performance a performance of something else.''}

    \hfill {\textendash} P.~Kivy, \textit{Orchestrating Platonism} \citep{kivy1988orchestrating}
\end{quote}

Musical works typically endure by being interpreted, but such interpretations are never neutral reproductions of a fully-specified underlying object. Rather, they are representations that differ (sometimes radically) in musical features: minimally, attributes like timing, articulation, ornamentation, timbre, and phrasing. Listeners and practitioners nonetheless treat many such differences as identity-preserving, (i.e., still ``the same piece'') and others as identity-breaking (e.g. resulting in derivative or distinct works). Though such judgments are contested, they exhibit structure in the form of stable expectations about dimensions of variation that are constitutive vs. expressive vs. errors vs. altering the work's identity. This structure has been largely opaque and investigated \textit{ad hoc}, without an empirical method for characterizing it at scale.

We hypothesize that generative music transformers point toward such a method, if somewhat obliquely. Models such as MusicGen~\citep{copet2024simple} and Magenta RealTime~2~\citep{magenta2026rt2} are trained to model \textit{recorded} music at scale, making their learned representations plausible encodings of both stable musical content and expressive behavior as their inputs and outputs implicitly contain both. We ask whether this hypothesized structure can be \emph{extracted} as an explicit decomposition of internal representations, rather than left implicit in generation behavior. A promising approach to extracting conceptual structure from such models involves sparse autoencoders (SAEs) on transformer residual streams \citep{bricken2023towards,templeton2024scaling,gao2024scaling-sae,cunningham2024sparse}, and on MusicGen specifically they recover concepts like genres, instruments, and timbres~\citep{singh2026discovering}. However, these methods traditionally produce flat dictionaries in which work identity and performance variation are implicitly jointly represented. Recovering the boundary between them as an explicit and measurable object would require some previously unspecified extra steps.

We propose a sparse-autoencoder architecture that performs this explicit decomposition, which we describe in \S\ref{sec:method}. In it, we use two parallel encoders which share a decoder, over a frozen model's residual stream. Both are trained jointly with paired contrastive losses on music data containing multiple performances of the same work (paired using only extracted audio features and work-level metadata). This procedure pushes one branch ($z_i$) toward work identity and the other ($z_j$) toward performance variation.

Overall, our contributions are:
\begin{enumerate}
    \item \textbf{A novel dual-contrastive sparse autoencoder (DC-SAE) architecture for factorizing complementary structure in transformers' internal representations} leveraging high-level metadata and contrastive learning, which we apply to separating musical identity and interpretation features (\S\ref{sec:method}).
    
    \item \textbf{Empirical evidence that this factorization separates identity from interpretive variation (\S\ref{sec:results-quant},~\S\ref{sec:results-emergent}).} We evaluate both branches at the work, recording, and performer levels on Classical, Jazz, and Pop Covers corpora of Western art and popular music, with MusicGen and Magenta RealTime~2.
    
    \item \textbf{Examples of interpretable variation features aligned with musical tradition (\S\ref{sec:results-gallery}).} We recover $z_j$ features which reflect stylistically appropriate types of variation, such as arrangement texture in cover songs, soloist style in jazz standards, and expressive microstructure in classical works.
    
    \item \textbf{Generation-time control via steering on learned variation directions (\S\ref{sec:results-steering}).} We demonstrate that injecting single $z_j$ decoder directions into a frozen backbone shifts generations toward the feature's description: in a listening study, listeners rate the intended description higher by $+0.69$ on a five-point scale ($p=.0039$).
\end{enumerate}

\section{Related Work}
\label{sec:related-work}

\textbf{Sparse-autoencoder mechanistic interpretability.} SAEs inherit the sparse-coding and dictionary-learning tradition of \citet{olshausen1997sparse}, while their use for transformer interpretability begins with applications to activations \citep{cunningham2024sparse,bricken2023towards} and scales to production language models \citep{templeton2024scaling}. Architectural variants include TopK SAEs \citep{makhzani2013ksparse,gao2024scaling-sae}, gated SAEs \citep{rajamanoharan2024improving}, and JumpReLU SAEs \citep{rajamanoharan2024jumprelu}. Recent work on contrastive SAEs in language \citep{wang2025tsae} adds a temporal contrastive loss to a single SAE so that different feature indices specialize in semantic vs.\ syntactic roles; we instead use two encoder branches with external-pair contrastive supervision, which produces two branches of one shared dictionary whose individual features can be inspected and used as separate intervention directions.

\textbf{Interpretability and probing of generative music models.} Probing studies show that MusicGen and Jukebox layer activations encode common music-theoretic concepts \citep{wei2024do,ma2024exploring,ma2024music}; independently, neural-encoding work with a separate generative music transformer (over symbolic MIDI rather than audio) finds that deeper transformer layers carry more contextual and disentangled musical features and better predict listener neural responses \citep{mischler2025impact}. SAE-based discovery on MusicGen extends this to features the data dictate \citep{singh2026discovering}. We factor that SAE space into work-identity and performance-variation branches. SynTheory \citep{wei2024do} could be plugged in as an auxiliary probe set on $z_i$ in future work.

\textbf{Content/style disentanglement in audio and music.} Existing audio disentanglement either operates on raw signals or codec embeddings rather than transformer activations \citep{koo2023music}, requires aligned symbolic-score grounding \citep{zeng2025disentangling}, or targets categorically distinct factors such as speaker identity in speech \citep{ren2024speaker,lin2023selfsupervised}. Cover-song / version identification learns work-identity invariance from large public corpora \citep{du2021bytecover,araz2024discogsvinet} but discards the variation it observes. V$^3$ \citep{wu2024v3} factors content from style under a within-vs-across-sample variance prior; that prior reverses sign at the granularity of within-work interpretation, where work identity is constant within a recording and the relevant variation lies across recordings of the same work. We replace the variance prior with work-level metadata as a contrastive supervision signal. \citet{koo2023music} similarly disentangle audio-effects style via contrastive learning at the embedding level; we lift the idea into transformer activations and target interpretive rather than mixing-engineering style.

\textbf{Performance analysis and expressive performance modeling.} The expressive-performance-modeling literature treats musical performance as a structured transformation of an underlying score, with systematic deviations in timing, dynamics, articulation, intonation, and timbre \citep{cancinochacon2018computational,lerch2021interdisciplinary}. High-precision corpora such as Batik-plays-Mozart \citep{hu2023batik} support note-level alignment between performances, scores, and musicological annotations, and large-scale symbolic resources such as GigaMIDI \citep{lee2025gigamidi} provide MIDI corpora with features relevant to expressive performance detection. Our work is complementary: rather than measuring deviations against a symbolic ground truth, we recover an interpretive feature basis directly from a generative model's representation of audio, requiring only work-level metadata.

\textbf{Generative music models.} We focus on MusicGen-Large because its autoregressive residual stream is accessible, open-weights, and already validated as a substrate for SAE-based music concept discovery \citep{copet2024simple,singh2026discovering}.  We repeat the decomposition on Magenta RealTime~2~\citep{magenta2026rt2}, a second open-weights autoregressive music transformer, to test whether the split is specific to one architecture and training corpus. Diffusion and DiT-style audio generators \citep{liu2023audioldm,melechovsky2023mustango,peebles2023scalable} have less direct residual-stream interfaces, so we leave them to future work.

\section{Method}
\label{sec:method}

Our goal is to learn an interpretable factorization of music transformer activations into two sets of features: those related to the identity of the work, and those related to variation in how the work is interpreted or performed. We develop an architecture to do this, which we refer to as a \emph{dual-contrastive SAE} (DC-SAE). This is a sparse autoencoder with two branches over transformer residual stream activations and is trained with contrastive objectives on same-work pairs using only work-level metadata, allowing the flexibility to extend to any corpus organized around work-like units such as classical works and movements, jazz standards, or covers of songs.

\subsection{Datasets}
\label{sec:method-datasets}

We instantiate this method on three cohorts, chosen to span a wide range of interpretive variation:
\begin{itemize}
    \item[\textbf{Classical}:] 100 works from $\approx$ 1{,}500 classical works in Wikidata \citep{vrandecic2014wikidata}, ranked by how many recordings MusicBrainz has for each work \citep{musicbrainz2026}, which we use as a proxy for popularity (total 101.2~hours of audio). Depending on the piece, recordings of each work may come from different conductors, soloists, or both. Interpretations may vary in timing, dynamics, articulation, and phrasing, for instance
    \item[\textbf{Jazz}:] iReal Pro is a widely used practice app that gives jazz musicians chord charts for standards. Its users maintain a list of 1{,}460 standards on the app's public forum \citep{irealproforum2026}, from which we sample the most played 100 (total 75.6~hours). Variation comes from different performer groups, which may alter harmonies, improvised solos, tempo, and other factors
    \item[\textbf{Pop}:] we sample 100 cover song families from \emph{SHS100K} \citep{xu2018keyinvariant}. Such covers may come from different artists, who can vary arrangement, instrumentation, and tempo (58.7~hours total)
\end{itemize}

We extract performer labels from track metadata and use them only for evaluation (group leaders for jazz, conductors and soloists for classical, cover artists for pop). All recordings are publicly accessible YouTube uploads. We use them for noncommercial research purposes only, do not redistribute audio, and list license information in Appendix~\ref{app:licensing}.

\subsection{Activation extraction}
\label{sec:method-activations}

We use \emph{MusicGen-Large}~\citep{copet2024simple} as our primary backbone, which is a 3.3B-parameter transformer trained on $\approx$20k hours of licensed music. We extract residual-stream activations primarily at layer~24, one of the middle-to-late layers selected for steering by prior SAE work on MusicGen~\citep{singh2026discovering} (we include a multi-layer ablation study in Appendix~\ref{app:layer-ablation}). Each 10-second window yields 501 token activations $\in \mathbb{R}^{2048}$. We train DC-SAE on sampled token activations. Before extraction, we convert audio to mono, resample to 32~kHz, normalize loudness, and trim nonmusical audio at start and end of each recording (full details in Appendix~\ref{app:preprocessing}).

To ensure our results are not exclusive to one backbone, we replicate this pipeline on \emph{Magenta RealTime~2}~\citep{magenta2026rt2}, a newer music transformer with 2.4B parameters. We extract activations at layer~15 of 20 where each window yields 250 token activations $\in \mathbb{R}^{3072}$. The contrastive weights and schedules are separate for each backbone (see Appendix~\ref{app:training}).

\subsection{Hard-negative mining}
\label{sec:method-pairs}

Our contrastive losses (\S\ref{sec:method-losses}) compare each training window, which we call an \textit{anchor}, with two other windows. We define \textit{pivots} as windows of the same work from other recordings, and use these as positives in $\mathcal{L}_{z_i}$, which encourages $z_i$ to encode work identity, and as negatives in $\mathcal{L}_{z_j}$, which encourages $z_j$ to encode performance variation. Negatives for $\mathcal{L}_{z_i}$ are windows of other works.

Pivots are most useful as negatives in $\mathcal{L}_{z_j}$ when they contain the \textit{same passage} as the anchor, because anchor and pivot then differ mainly in performance rather than the underlying musical content. However, since recordings may differ in tempo, we cannot match passages by timestamp. Instead, we select pivot windows using \textit{MERT-v1-330M} \citep{li2023mert}, an audio embedding model. Within each batch, we first rank windows of the anchor work from other recordings by MERT embedding cosine similarity to the anchor, and then keep the top $\kappa$ as pivots. Though this is a coarse approximation to passage alignment, it helps select pivots with similar musical content to the anchor, which makes them hard negatives for $\mathcal{L}_{z_j}$. We sample negatives for $\mathcal{L}_{z_i}$ from windows of other works in the same batch, cycling through works and recordings in a fixed order.

\subsection{Architecture}
\label{sec:method-arch}

\begin{figure}[t]
    \centering
    \includegraphics[width=\linewidth]{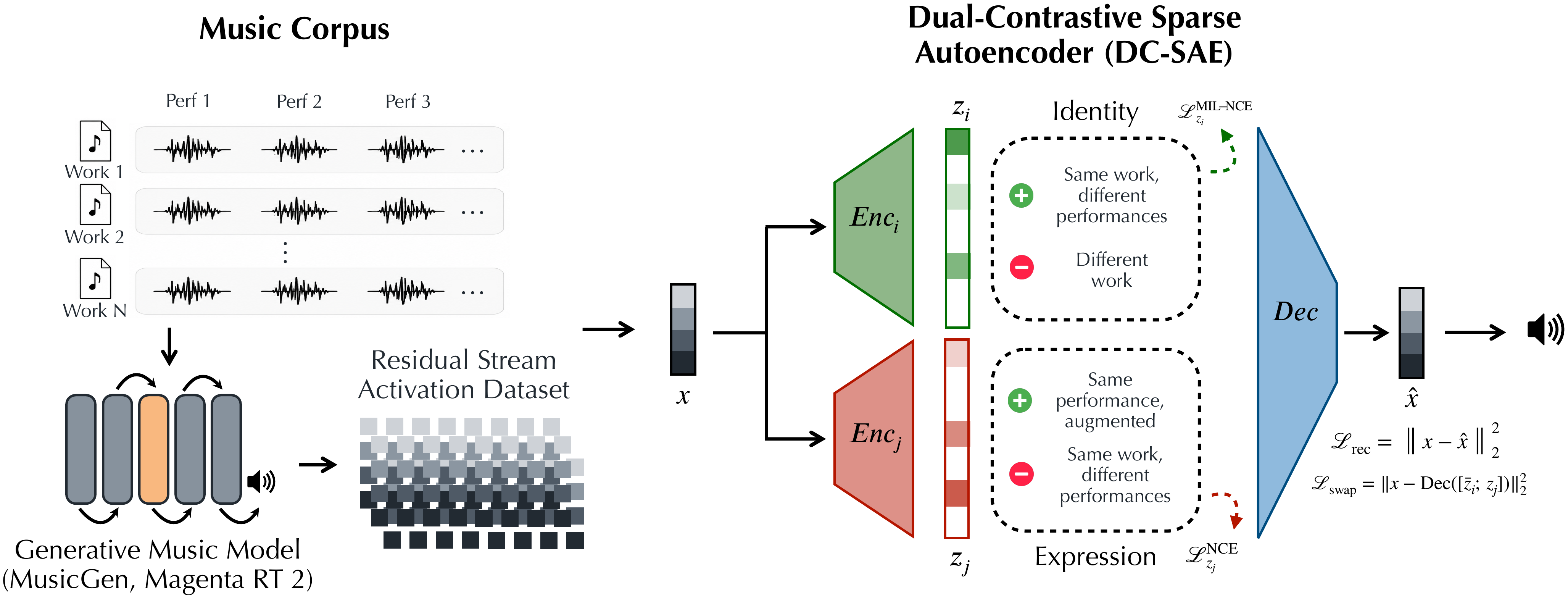}
    \caption{DC-SAE factorizes residual stream activations into two sparse codes. Code $z_i$ (``Identity'') encodes work identity, and code $z_j$ (``Expression'') encodes performance variation. We reconstruct activations from both codes jointly with a shared linear decoder. Pivots, which are windows of the anchor's work from other recordings, act as positives for $z_i$ and as hard negatives for $z_j$. We train the decoder with reconstruction loss $\mathcal{L}_{\mathrm{rec}}$ and swap loss $\mathcal{L}_{\mathrm{swap}}$. In $\mathcal{L}_{\mathrm{swap}}$, we decode from $\bar{z}_i$, the mean of $z_i$ over windows of the same work, in place of $z_i$.}
    \label{fig:architecture}
\end{figure}

The DC-SAE consists of two parallel $k$-sparse autoencoders~\citep{makhzani2013ksparse} that share a linear decoder over their concatenated codes (see Figure~\ref{fig:architecture}); the branches are architecturally identical and learn to specialize only via the contrastive objectives (\S\ref{sec:method-losses}). Each encoder $E_b: \mathbb{R}^{d} \to \mathbb{R}^{m}$ for $b \in \{i, j\}$ maps a residual-stream activation vector $\mathbf{x} \in \mathbb{R}^{d}$ to a sparse code:
\begin{equation}
z_b \;=\; E_b(\mathbf{x}) \;=\; \mathrm{TopK}_{k}\!\bigl(\mathrm{ReLU}(\mathbf{W}_b (\mathbf{x} - \mathbf{b}_d) + \mathbf{b}_b)\bigr),
\end{equation}
where $\mathrm{TopK}_{k}$ keeps the $k$ largest entries and sets all others to zero. Following prior work~\citep{gao2024scaling-sae}, we subtract the decoder bias $\mathbf{b}_d$ from $\mathbf{x}$ before encoding. We then reconstruct the activation from both codes with the aforementioned shared decoder $D: \mathbb{R}^{2m} \to \mathbb{R}^{d}$:
\begin{equation}
\hat{\mathbf{x}} \;=\; D([z_i;\, z_j]) \;=\; \mathbf{W}_d \, [z_i;\, z_j] + \mathbf{b}_d,
\end{equation}
so the branches write into disjoint blocks of a dictionary which must additively explain the original activation. Our contrastive losses and swap loss (\S\ref{sec:method-losses}) need to compare full windows (i.e. not single tokens). To compute a window-level code for this, we average activations before TopK across all 100 token positions in the window. We use $m = 32{,}768$ and $k = 50$ per branch for both backbones. Relative to activation size, this gives dictionaries $16\times$ larger for MusicGen-Large ($d = 2048$) and $10.7\times$ larger for Magenta RealTime~2 ($d = 3072$).

\subsection{Training objective}
\label{sec:method-losses}

To train DC-SAE, we minimize a weighted sum of four losses:
\begin{equation}
    \mathcal{L} \;=\; \mathcal{L}_{\mathrm{rec}} + \alpha_i\, \mathcal{L}_{z_i} + \alpha_j\, \mathcal{L}_{z_j} + \alpha_{\mathrm{swap}}\, \mathcal{L}_{\mathrm{swap}}.
\end{equation}
For each anchor in a batch, we compute four kinds of activations: clean activation $x_{\mathrm{base}}$, augmented activation $x_{\mathrm{aug}}$ from a perturbed copy of the same audio, pivots $\{x_{\mathrm{piv}}^{(1)}, \ldots, x_{\mathrm{piv}}^{(\kappa)}\}$ (\S\ref{sec:method-pairs}), and negatives from other works. We compute reconstruction loss on $x_{\mathrm{base}}$ only:
\begin{equation}
    \mathcal{L}_{\mathrm{rec}} \;=\; \big\| \hat{x}_{\mathrm{base}} - x_{\mathrm{base}} \big\|_2^2 .
\end{equation}
Both contrastive losses compare window codes, which we normalize to unit $L_2$ norm. We define similarity $s_{\tau}(a, u) = \exp(\langle a,\, u\rangle / \tau)$ with temperature $\tau = 0.1$, and we define one NCE loss for anchor $a$, set of positives $P$, and set of negatives $N$ s.t. $P$ and $N$ do not share windows:
\begin{equation}
    \mathcal{L}_{\mathrm{NCE}}(a;\, P,\, N) \;=\; -\log\, \frac{\sum_{p \in P}\, s_{\tau}(a,\, p)}{\sum_{q \in P \cup N}\, s_{\tau}(a,\, q)} .
\end{equation}
For $|P| > 1$ this is the log-sum-over-positives aggregation of MIL-NCE \citep{miech2020endtoend} (anchor should match at least one positive). For $|P| = 1$, it reduces to InfoNCE \citep{vandenoord2018cpc} against a fixed per-anchor bag of $|N|$ sampled negatives. We apply this same loss to both branches, with pivots on opposite sides:
\begin{align}
    \mathcal{L}_{z_i} &\;=\; \mathcal{L}_{\mathrm{NCE}}\big(z_i^{\mathrm{base}};\; \{z_i^{\mathrm{piv},\,1:\kappa_i^+}\},\; \{z_i^{\mathrm{neg},\,1:k_i^-}\}\big), && \kappa_i^+ = 4 \text{ positives (MIL-NCE)}, \\
    \mathcal{L}_{z_j} &\;=\; \mathcal{L}_{\mathrm{NCE}}\big(z_j^{\mathrm{base}};\; \{z_j^{\mathrm{aug}}\},\; \{z_j^{\mathrm{piv},\,1:k_j^-}\}\big), && \text{1 positive (InfoNCE)},
\end{align}
where $\mathrm{piv}$ indexes pivots in order of MERT similarity (\S\ref{sec:method-pairs}), and $\mathrm{neg}$ indexes windows of other works in the batch. We average both losses over anchors that have at least one pivot. Windows without pivots in the batch contribute only to $\mathcal{L}_{\mathrm{rec}}$. Pivots act as positives in $\mathcal{L}_{z_i}$ and as negatives in $\mathcal{L}_{z_j}$. In $\mathcal{L}_{z_j}$, positive and negatives come from the same work as the anchor, so $z_j$ can only tell them apart using recording- or performance-specific information.

In order to make $z_i$ and $z_j$ factor each activation as intended, we add a swap loss. Let $\bar{z}_i^{\,w}$ be the mean of $z_i$ over windows of the anchor's work $w$ in the batch. We treat $\bar{z}_i^{\,w}$ as a constant by applying stop gradient $\mathrm{sg}(\cdot)$. In $\mathcal{L}_{\mathrm{swap}}$, we decode each of $T$ sampled token positions from $\bar{z}_i^{\,w}$ combined with the anchor's own $z_j$ for that token:
\begin{equation}
    \mathcal{L}_{\mathrm{swap}} \;=\; \frac{1}{Td} \sum_{t=1}^{T} \big\| D\big([\,\mathrm{sg}(\bar{z}_i^{\,w});\, z_{j,t}^{\mathrm{base}}\,]\big) - x_{\mathrm{base},t} \big\|_2^2 .
\end{equation}
We can only reconstruct the anchor accurately from these codes if $z_i$ encodes content shared across recordings of the work, and $z_j$ encodes everything specific to the window. This swap loss therefore helps to enforce the intended split between branches. Multi-Level VAEs \citep{bouchacourt2018mlvae} use one shared content code for each group, and \citet{mathieu2016disentangling} reconstruct inputs from codes of other examples in the same class during training. We instead keep a separate $z_i$ for each window and replace it with the mean over the work.

We list set sizes ($\kappa_i^+$, $k_i^-$, $k_j^-$), adaptive weight $\alpha_{\mathrm{swap}}$, full loss definitions, training schedules, and compute details in Appendices~\ref{app:training} and~\ref{app:compute}. In Appendix~\ref{app:swap-ablation}, we ablate swap loss by comparing models trained with and without it, with other settings matched.

In order to obtain positives for $\mathcal{L}_{z_j}$, we apply a deterministic augmentation to each anchor audio before passing it through the backbone. Augmentations change room acoustics, microphone, EQ, bandwidth, noise, timing jitter, dynamics, clipping, or codec artifacts, but on the same recording. We describe all augmentation types in Appendix~\ref{app:augmentations}.
\section{Results}
\label{sec:results}

We first visualize decoder directions from both branches (\S\ref{sec:results-geometry}). We then test the following hypotheses:
\begin{enumerate}[nosep,label=\textbf{H\arabic*}]
    \item\label{item:h_work} $z_i$ contains information about work identity (\S\ref{sec:results-quant})
    \item\label{item:h_recording} $z_j$ contains information about recordings and performers (\S\ref{sec:results-emergent})
    \item\label{item:h_interp} $z_j$ features are musically interpretable (\S\ref{sec:results-gallery})
    \item\label{item:h_steering} Steering generation along individual $z_j$ features produces changes that listeners can match to corresponding descriptions (\S\ref{sec:results-steering})
\end{enumerate}

\subsection{Decoder geometry}
\label{sec:results-geometry}

\begin{figure}[t]
    \centering
    \includegraphics[width=\linewidth]{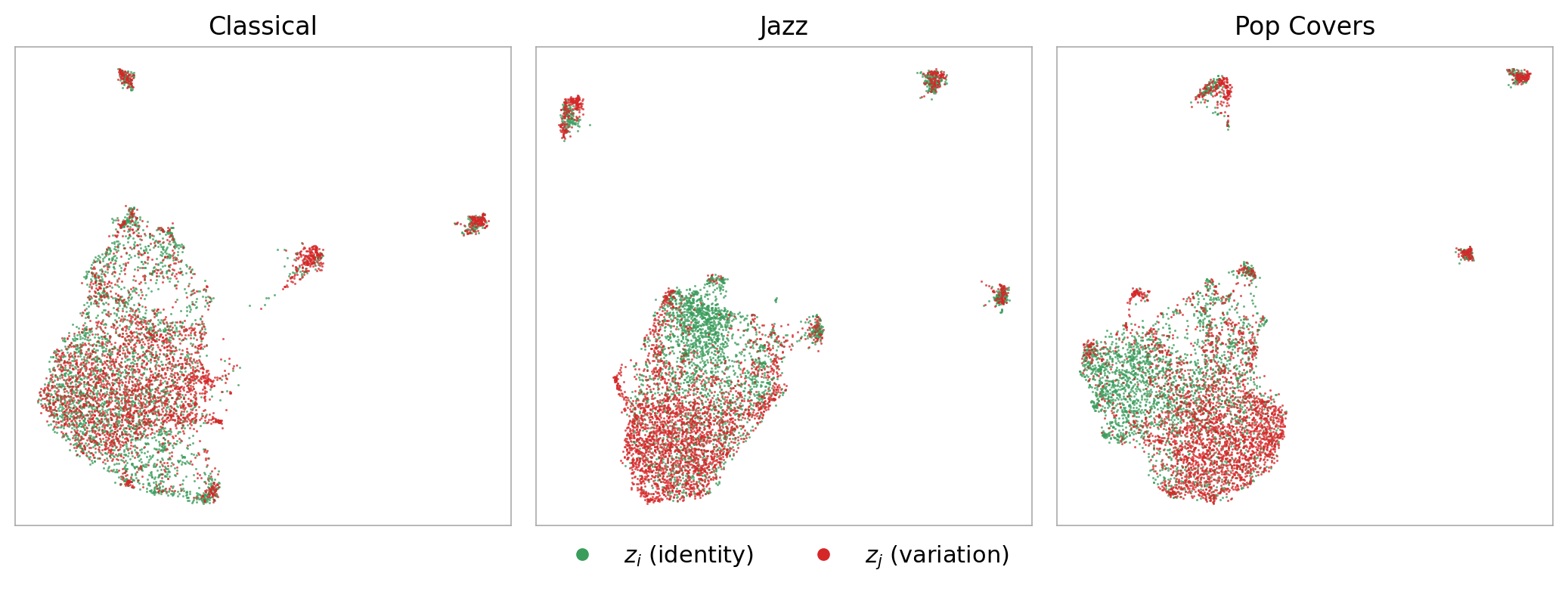}
    \caption{Cosine UMAP of $3{,}000$ active decoder directions per branch for the MusicGen DC-SAE. Green: identity ($z_i$); red: variation ($z_j$). Coordinates are fit per panel.}
    \label{fig:decoder-geometry}
\end{figure}

To first gain a broad qualitative view of branch specialization, we visualize decoder directions from each branch. In Figure~\ref{fig:decoder-geometry}, we embed active decoder directions from both branches with UMAP under cosine distance. We show feature prevalence in Appendix~\ref{app:prevalence}. For Jazz and Pop Covers, local neighborhoods frequently contain directions from one primary branch, which suggests that each branch learns directions distinct from the other. For Classical, more neighborhoods mix directions from both branches. In order to examine what is encoded by each branch, we turn to probes on work identity (\S\ref{sec:results-quant}) and on recordings and performers (\S\ref{sec:results-emergent}).

\subsection{Work identity}
\label{sec:results-quant}

To test whether $z_i$ contains work identity, we use two evaluations that allow for different amounts of supervision. In both, we compare against CLAP \citep{wu2023largescale}, an audio and text embedding model, along with MERT and a vanilla SAE. In Table~\ref{tab:probes}(a), we train a balanced logistic regression probe on training recordings and test it on additional held out recordings of the same 50 works in each corpus (chance $=0.02$; see Appendix~\ref{app:probe-methodology} for full details). In Table~\ref{tab:probes}(b), we test on held-out works using verification: we decide whether two recordings come from the same work using only similarity between their representations, without training a classifier (balanced accuracy, chance $=0.5$).

\begin{table}[t]
    \centering
    \caption{Work identity on MusicGen. \emph{(a)} Work classification: we train a probe on some recordings and test it on other recordings of the same 50 works, excluding reuploads of training recordings ($n = 238$ / $236$ / $250$; chance $=0.02$). \emph{(b)} Held-out works: we classify whether two recordings come from the same work using similarity alone (chance $=0.5$). Vanilla SAE uses our architecture with reconstruction loss only. \textbf{Bold} marks best and \underline{underline} second best in each row. We describe protocols in Appendix~\ref{app:probe-methodology} and report raw residual stream and MRT2 results in Appendices~\ref{app:residual} and~\ref{app:mrt2}.}
    \label{tab:probes}
    \small
    \setlength{\tabcolsep}{4pt}
    \begin{tabular*}{\linewidth}{@{\extracolsep{\fill}} l c c c c c c @{}}
        \toprule
        & \multicolumn{3}{c}{Baselines} & \multicolumn{3}{c}{DC-SAE} \\
        \cmidrule(lr){2-4} \cmidrule(lr){5-7}
        Corpus & CLAP & MERT & Vanilla SAE & $z_i$ & $z_j$ & $[z_i;\,z_j]$ \\
        \midrule
        \multicolumn{7}{l}{\textit{(a) Work classification, held-out transfer (chance $0.020$)}} \\
        \midrule
        Classical    & 0.113 & 0.727 & 0.735 & \textbf{0.899} & 0.723 & \underline{0.887} \\
        Jazz         & 0.038 & 0.047 & \underline{0.114} & \textbf{0.174} & 0.106 & \underline{0.114} \\
        Pop Covers   & 0.040 & 0.148 & 0.232 & \textbf{0.372} & 0.244 & \underline{0.360} \\
        \midrule
        \multicolumn{7}{l}{\textit{(b) Unseen-work verification (chance $0.500$)}} \\
        \midrule
        Classical    & 0.710 & 0.846 & 0.808 & \textbf{0.912} & 0.813 & \underline{0.852} \\
        Jazz         & 0.529 & 0.559 & 0.568 & \textbf{0.610} & 0.565 & \underline{0.571} \\
        Pop Covers   & 0.565 & 0.584 & 0.620 & \textbf{0.728} & 0.620 & \underline{0.635} \\
        \bottomrule
    \end{tabular*}
\end{table}

With $z_i$, we obtain highest accuracy on all three corpora, with the highest score on Classical ($0.899$). Compared with vanilla SAE, which shares architecture, data, and reconstruction loss, $z_i$ improves accuracy by $0.164$ on Classical, $0.06$ on Jazz, and $0.14$ on Pop Covers. Reconstruction error for DC-SAE stays within $2.5\%$ of vanilla SAE, except on Jazz ($7.3\%$; Table~\ref{tab:val-recon}). The gains translate to unseen works as well: in block \textit{(b)}, $z_i$ is again best on every corpus, beating the strongest baseline in each row by $0.042$--$0.108$. $z_j$ consistently ranks lower, and on Classical falls below MERT, consistent with a branch meant to exclude work identity. We test what $z_j$ \textit{does} contain (information about recordings and performers), in \S\ref{sec:results-emergent}.

We observe highest accuracy on Classical and lowest on Jazz, which comports with how much performers in each tradition modify works. Classical performers typically stay close to the score, while jazz musicians commonly rework melodies, keys, forms, and solos.

\subsection{Robustness and emergent performer structure}
\label{sec:results-emergent}

We next test whether $z_j$ contains information about recordings and performers. To this end, we conduct two evaluations. In Table~\ref{tab:robustness}(a), we use verification to test whether two windows of a work come from the same recording (chance $=0.5$). We test on clean audio and on audio with augmentations held out from DC-SAE training (codec round trips, EQ and filtering, colored noise, low frequency hum, and gain shifts). In Table~\ref{tab:robustness}(b), we test whether performer information transfers to unseen works. For performers with at least three works, we train performer probes on some works and test them on recordings of other works (chance $=0.013$--$0.026$).

\begin{table}[!htb]
    \centering
    \caption{Recording and performer information on MusicGen; columns as in Table~\ref{tab:probes}. \emph{(a)} Recording verification: we test whether two windows of a work come from the same recording, on clean audio and on audio with held out augmentations (``aug,'' chance $=0.5$). \emph{(b)} Performer probe: we train on some works and test on recordings of other works, using clean audio (chance $0.013$--$0.026$). \textbf{Bold} marks best and \underline{underline} second best in each row. We describe protocols in Appendix~\ref{app:probe-methodology}.}
    \label{tab:robustness}
    \small
    \setlength{\tabcolsep}{4pt}
    \begin{tabular*}{\linewidth}{@{\extracolsep{\fill}} l c c c c c c @{}}
        \toprule
        & \multicolumn{3}{c}{Baselines} & \multicolumn{3}{c}{DC-SAE} \\
        \cmidrule(lr){2-4} \cmidrule(lr){5-7}
        Corpus & CLAP & MERT & Vanilla SAE & $z_i$ & $z_j$ & $[z_i;\,z_j]$ \\
        \midrule
        \multicolumn{7}{l}{\textit{(a) Same-recording verification (chance $0.500$)}} \\
        \midrule
        Classical         & 0.554 & 0.600 & 0.619 & 0.571 & \textbf{0.667} & \underline{0.661} \\
        Classical (aug)   & 0.533 & 0.566 & 0.578 & 0.555 & \textbf{0.649} & \underline{0.646} \\
        Jazz              & 0.636 & 0.754 & 0.720 & 0.754 & \underline{0.785} & \textbf{0.789} \\
        Jazz (aug)        & 0.576 & 0.683 & 0.655 & 0.663 & \underline{0.751} & \textbf{0.753} \\
        Pop Covers        & 0.657 & 0.750 & 0.741 & 0.754 & \underline{0.792} & \textbf{0.799} \\
        Pop Covers (aug)  & 0.580 & 0.676 & 0.653 & 0.678 & \underline{0.746} & \textbf{0.751} \\
        \midrule
        \multicolumn{7}{l}{\textit{(b) Cross-work performer probe, unseen works, clean audio (chance $0.013$--$0.026$)}} \\
        \midrule
        Classical         & 0.098 & 0.166 & 0.185 & 0.150 & \textbf{0.269} & \underline{0.245} \\
        Jazz              & 0.075 & 0.274 & 0.269 & 0.214 & \underline{0.341} & \textbf{0.353} \\
        Pop Covers        & 0.093 & 0.289 & 0.273 & 0.232 & \underline{0.311} & \textbf{0.326} \\
        \bottomrule
    \end{tabular*}
\end{table}

With $z_j$ or $[z_i;\,z_j]$, we obtain highest accuracy in every recording verification row, on both clean and augmented audio. Where concatenation wins, $z_j$ alone is within $0.007$ of it. Under augmentation, our lead over the strongest baseline grows from $0.035$ to $0.049$ on clean audio to $0.070$ to $0.075$ on augmented audio. This suggests that $z_j$ keeps information about each particular performance even when recording conditions shift in ways absent from training. $z_i$ also contains some information about recordings, but trails $z_j$ in every row.

The performer rows add a second check because performer labels are not used in training. $z_j$ or $[z_i;\,z_j]$ beats CLAP, MERT, and  vanilla SAE on all three corpora. The Classical row is strongest in $z_j$ alone; the concatenation is strongest on Jazz and Pop Covers, where performer labels can co-vary with repertoire, arrangement, and instrumentation across works. The raw residual stream is a strong non-interpretable baseline and exceeds both branches on Jazz and Pop Covers (Appendix~\ref{app:residual}). We interpret this as evidence for emergent performer-related structure, with performer identity still entangled with repertoire and recording context.

\subsection{Backbone transfer}
\label{sec:results-transfer}

To test that the factorization is not specific to one model family, we run the same pipeline on MRT2 (\S\ref{sec:method-activations}). Table~\ref{tab:mrt2-transfer} macro-averages each evaluation over corpora (per-corpus tables are in Appendix~\ref{app:mrt2}).

\begin{table}[t]
    \centering
    \caption{Backbone transfer to Magenta RealTime~2, macro-averaged over the three corpora on clean audio (per-corpus values in Appendix~\ref{app:mrt2}). Vanilla SAE is the step-$5{,}000$ MRT2 model trained with reconstruction only; the raw layer-15 residual-stream baseline is reported in Appendix~\ref{app:residual}. Chance by row: $0.02$, $0.5$, $0.5$, $0.018$. \textbf{Bold} best, \underline{underline} second-best per row.}
    \label{tab:mrt2-transfer}
    \small
    \setlength{\tabcolsep}{4pt}
    \begin{tabular*}{\linewidth}{@{\extracolsep{\fill}} l c c c c c c @{}}
        \toprule
        & \multicolumn{3}{c}{Baselines} & \multicolumn{3}{c}{DC-SAE} \\
        \cmidrule(lr){2-4} \cmidrule(lr){5-7}
        Evaluation & CLAP & MERT & Vanilla SAE & $z_i$ & $z_j$ & $[z_i;\,z_j]$ \\
        \midrule
        Work classification              & 0.064 & 0.307 & 0.399 & \textbf{0.435} & 0.365 & \underline{0.433} \\
        Unseen-work verification       & 0.601 & 0.663 & 0.639 & \textbf{0.737} & 0.632 & \underline{0.681} \\
        Same-recording verification      & 0.616 & 0.701 & 0.748 & 0.702 & \underline{0.756} & \textbf{0.760} \\
        Cross-work performer             & 0.089 & 0.243 & \textbf{0.303} & 0.253 & 0.287 & \underline{0.298} \\
        \bottomrule
    \end{tabular*}
\end{table}

On MRT2, we find that work identity results transfer but variation results transfer only partly. For work identity, $z_i$ again scores high on verification for unseen works ($0.737$ vs. $0.663$ for strongest baseline) and on work classification ($0.435$), although raw residual stream activations exceed it here ($0.440$; Appendix~\ref{app:residual}). For variation, $[z_i;\,z_j]$ beats vanilla SAE on recording verification only narrowly ($0.760$ vs. $0.748$), vanilla SAE scores highest on performer probes, and raw residual stream activations beat both branches on both evaluations. We suspect that closing this gap requires tuning for each backbone, which we leave to future work.

\subsection{Feature gallery}
\label{sec:results-gallery}

In order to observe what kinds of musical properties $z_j$ features capture, we present examples here of individual features. We label features automatically (see Appendix~\ref{app:autointerp}). For each feature, we use a music captioning model~\citep{musicflamingo2025} to describe the ten top activating windows, contrast these windows with acoustically similar windows on which the feature is inactive, use a language model to write a brief label, and finally score how well the windows support the provided label. We observe that such automated labels work well for genre, instrumentation, and broad mood, but less well for fine details of performance. We therefore use them only to rank candidates, and then check the gallery and steering figure labels by hand (Appendix~\ref{app:gallery}).

\begin{figure}[t]
    \centering
    \begin{minipage}[t]{0.32\linewidth}
        \centering
        \includegraphics[width=\linewidth]{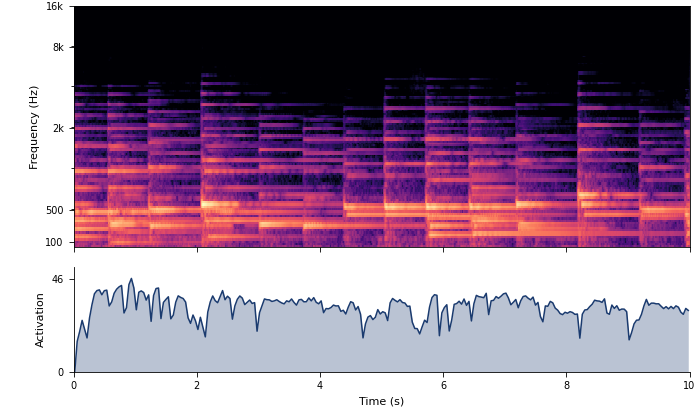}\\[-1pt]
        {\scriptsize MRT2, Classical, $z_j$\\
        \texttt{f40527}\\
        \emph{slow, sustained passages with exceptionally soft attacks}}
    \end{minipage}\hfill
    \begin{minipage}[t]{0.32\linewidth}
        \centering
        \includegraphics[width=\linewidth]{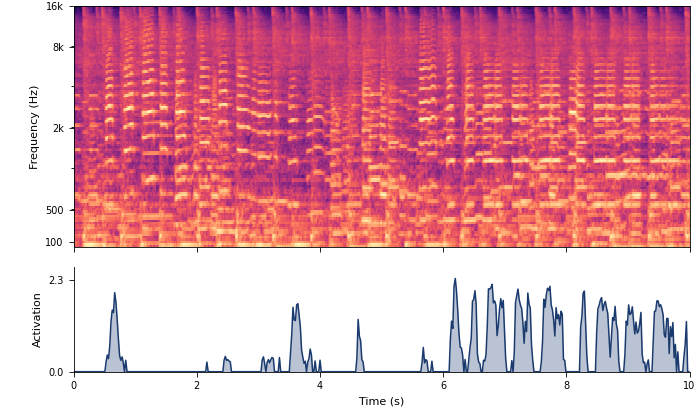}\\[-1pt]
        {\scriptsize MusicGen, Jazz, $z_j$\\
        \texttt{f49321}\\
        \emph{bright jazz trumpet solos in the upper register}}
    \end{minipage}\hfill
    \begin{minipage}[t]{0.32\linewidth}
        \centering
        \includegraphics[width=\linewidth]{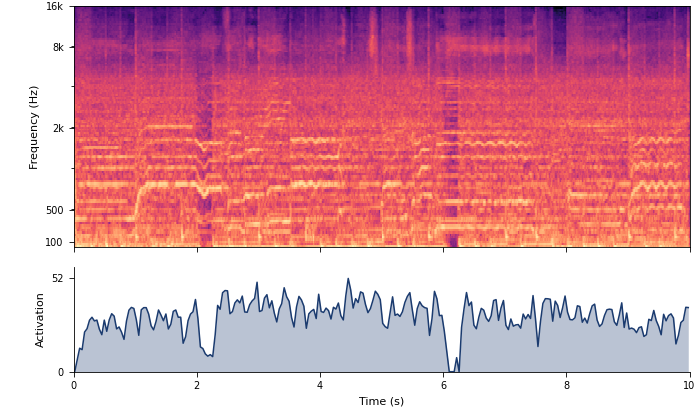}\\[-1pt]
        {\scriptsize MRT2, Pop Covers, $z_j$\\
        \texttt{f42263}\\
        \emph{heavily distorted electric guitar power chords}}
    \end{minipage}
    \caption{Three $z_j$ features across the corpora and backbones. Each panel pairs a top-activating $10$\,s mel spectrogram with the feature's activation trace, so labels can be checked against activation patterns. Full gallery in Appendix~\ref{app:gallery}.}
    \label{fig:gallery}
\end{figure}

Figure~\ref{fig:gallery} shows three $z_j$ features: slow sustained passages with exceptionally soft attacks in Classical, bright upper-register trumpet solos in Jazz, and heavily distorted electric guitar power chords in Pop Covers. Two come from MRT2 and one from MusicGen. Across our full gallery, features also differ by tradition in an expected way. \citet{davies2001musical} calls works ``thick'' when their scores determine many properties of a performance, and thin when not. For thick works such as classical pieces, we find features for fine details of phrasing, attack, pedaling, and expressive contour, as in our soft attack feature. For thin works such as jazz standards and pop songs, we more often find features for instrumentation, register, arrangement, and production texture.

\subsection{Generation-time feature interventions}
\label{sec:results-steering}
Finally, we test whether $z_j$ features give useful control over generation. Candidates are retained $z_j$ features with audited descriptions. For each, we generate from a neutral prompt while injecting the feature's decoder direction into the frozen backbone's residual stream (i.e. MusicGen layer 24 or MRT2 layer 15). We then pair the result with an unsteered generation from the same prompt. We screen candidates to the top quartile of the pool for both activation increase and MERT embedding space change under injection.

\paragraph{Listening study.} We ran a blinded study in which ten paid (\$12/h) listeners completed 24 trials each, balanced across the two backbones and the three corpora. Each trial included a matched pair of unsteered and steered clips and solicited match ratings of the intended feature description and of two comparison descriptions from the same backbone and corpus (on a 1--5 scale). Listeners rated the intended description higher than the comparisons overall ($+0.69$; listener-cluster bootstrap 95\% CI $[0.39,\,0.96]$; 9 of 10 listeners positive) and within every backbone and corpus (Table~\ref{tab:listening}). The effect is larger for MusicGen than for MRT2 (sign-flip $p=.0039$ on the per-listener MusicGen$-$MRT2 difference), while the generator-by-corpus interaction is not significant ($p=.650$). This study measures description matching over screened features, and thus supports an aggregate shift toward the intended description.

\begin{table}[!htb]
    \centering
    \caption{Listening study ($N=10$, 240 trials): mean 1--5 rating of the intended description vs. the mean of the two comparison descriptions, the per-listener mean difference, and its exact sign-flip $p$.}
    \label{tab:listening}
    \small
    \setlength{\tabcolsep}{5pt}
    \begin{tabular}{l c c c c}
        \toprule
        Scope & Target & Comparison & Difference & $p$ \\
        \midrule
        Overall            & $2.91$ & $2.23$ & $+0.69$ & $.0039$ \\
        \midrule
        MusicGen           & $3.09$ & $2.09$ & $+1.00$ & $.0039$ \\
        MRT2               & $2.73$ & $2.37$ & $+0.37$ & $.0332$ \\
        \midrule
        Classical          & $3.02$ & $2.36$ & $+0.67$ & $.0117$ \\
        Jazz               & $2.89$ & $2.17$ & $+0.72$ & $.0098$ \\
        Pop Covers         & $2.83$ & $2.16$ & $+0.67$ & $.0195$ \\
        \bottomrule
    \end{tabular}
\end{table}

\begin{figure}[t]
    \centering
    \setlength{\tabcolsep}{1pt}
    \renewcommand{\arraystretch}{0.85}
    \begin{tabular}{c@{\hspace{2pt}}cc@{\hspace{14pt}}cc}
        & \multicolumn{2}{c}{\scriptsize MusicGen} & \multicolumn{2}{c@{}}{\scriptsize Magenta RealTime~2} \\
        & \scriptsize unsteered & \scriptsize steered & \scriptsize unsteered & \scriptsize steered \\
        \rotatebox{90}{\makebox[0.082\linewidth][c]{\scriptsize Classical}} &
        \includegraphics[width=0.232\linewidth]{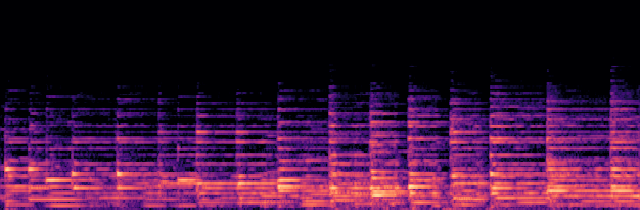} &
        \includegraphics[width=0.232\linewidth]{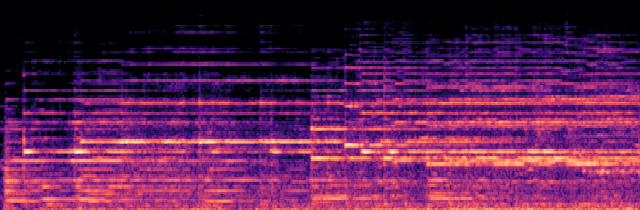} &
        \includegraphics[width=0.232\linewidth]{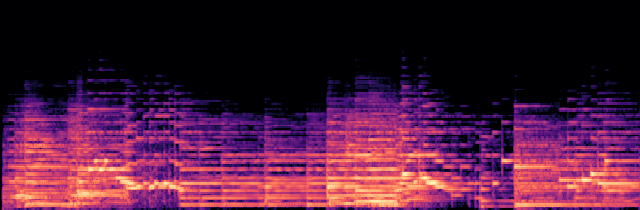} &
        \includegraphics[width=0.232\linewidth]{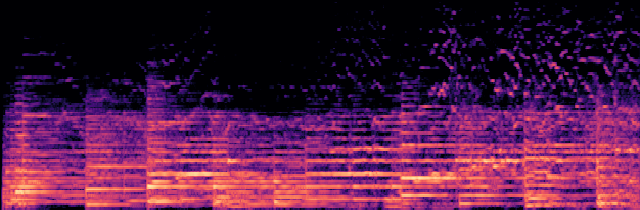} \\
        & \multicolumn{2}{c}{\scriptsize \texttt{f46505}: bright plucked harpsichord timbre} & \multicolumn{2}{c@{}}{\scriptsize \texttt{f35167}: rapid virtuosic high-register runs} \\[2pt]
        \rotatebox{90}{\makebox[0.082\linewidth][c]{\scriptsize Jazz}} &
        \includegraphics[width=0.232\linewidth]{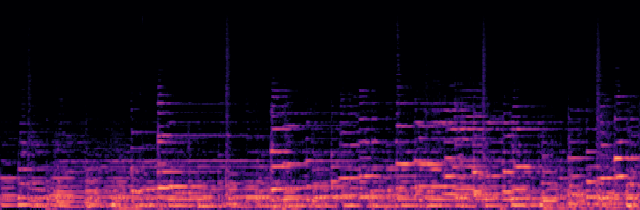} &
        \includegraphics[width=0.232\linewidth]{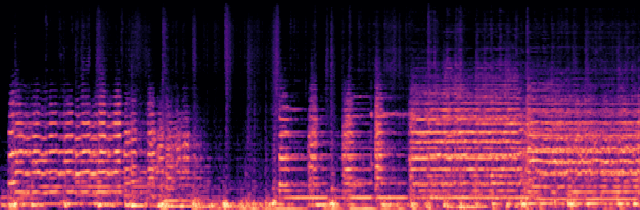} &
        \includegraphics[width=0.232\linewidth]{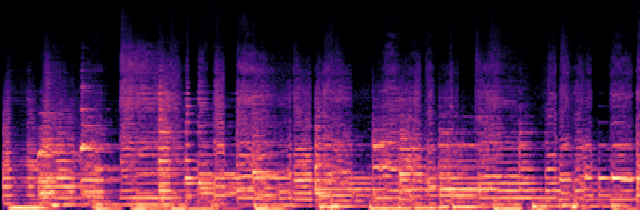} &
        \includegraphics[width=0.232\linewidth]{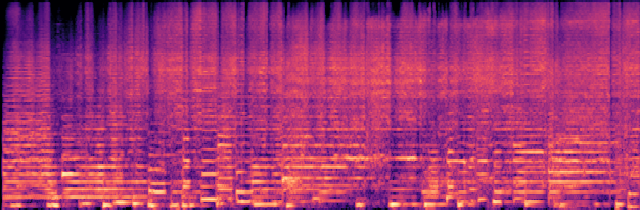} \\
        & \multicolumn{2}{c}{\scriptsize \texttt{f54729}: improvisational jazz piano, swing feel} & \multicolumn{2}{c@{}}{\scriptsize \texttt{f62220}: sustained brass-section melodies} \\[2pt]
        \rotatebox{90}{\makebox[0.082\linewidth][c]{\scriptsize Pop Covers}} &
        \includegraphics[width=0.232\linewidth]{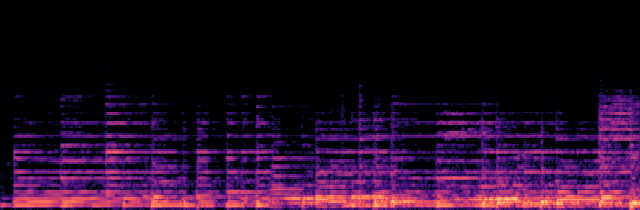} &
        \includegraphics[width=0.232\linewidth]{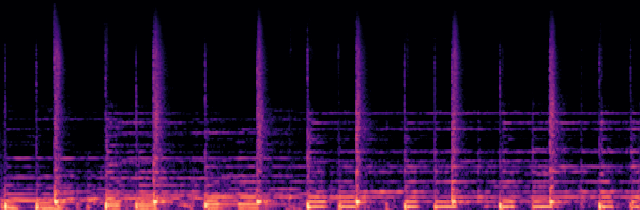} &
        \includegraphics[width=0.232\linewidth]{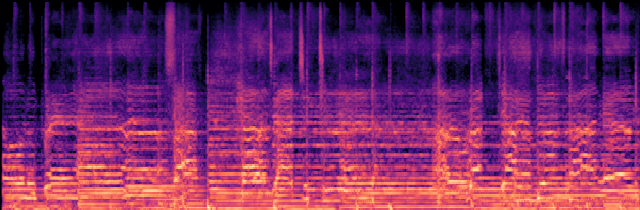} &
        \includegraphics[width=0.232\linewidth]{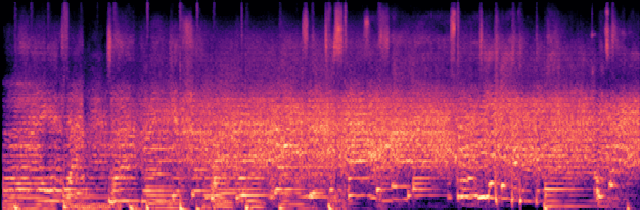} \\
        & \multicolumn{2}{c}{\scriptsize \texttt{f40860}: rhythmic transients, percussive attacks} & \multicolumn{2}{c@{}}{\scriptsize \texttt{f56009}: live audience applause and cheering} \\
    \end{tabular}
    \caption{Matched unsteered and steered $10$\,s generations for each backbone and corpus, with the steered feature listed under each pair (examples from listener study).}
    \label{fig:listening-grid}
\end{figure}

\paragraph{Example generations.}
Figure~\ref{fig:listening-grid} shows one unsteered and steered pair per backbone and corpus, using the feature listeners rated highest in each cell. In MRT2 Classical, steering adds textured energy in upper frequency bands over an otherwise similar accompaniment, matching the feature description of high register runs. In MusicGen Pop Covers, steering adds regular vertical stripes across all frequencies, matching the feature description of percussive attacks. In Figure~\ref{fig:steering-triples} in Appendix~\ref{app:steering}, we show sets of three generations we audited, comparing $z_j$, $z_i$, and vanilla SAE directions on the same source and target recordings, along with commentary on each. These examples are qualitative, but we discuss them to connect our quantitative results to what listeners in our study heard.

\paragraph{Additional steering experiments.}
In Appendix~\ref{app:steering}, we report a benchmark in MERT embedding space that uses source and target recordings of the same work. For each pair, we find the feature whose activation rises most from source to target, add this corresponding direction when generating a $10$-second continuation of the source, and then measure gain in MERT target margin against a matched random control. We include tables for each corpus, a reference using raw residual stream activations, and a check using CLAP embeddings. On every corpus, the top ranked $z_j$ feature gives the strongest interpretable direction, although steering with raw residual stream activations pushes generations further on Jazz and Pop Covers and absolute effects are modest. In Appendix~\ref{app:difference-steering}, we add a case study that steers continuations of one pop recording toward cover versions.

\section{Limitations}
\label{sec:limitations}

Importantly, all of our evidence comes from inside two models, i.e. probes, feature inspection, and steering in MusicGen-Large layer 24 and Magenta RealTime~2 layer 15, on corpora consisting of Western art and popular music. These results offer a glimpse into how such models organize these corpora, and they suggest, but do not yet directly test, hypotheses about how humans might similarly judge distinctions and variations of musical works.

Even more broadly, we certainly do not intend to make strong claims on the basis of this evidence about what a musical work is, or about where any given tradition should draw lines between works and their performances. We see this approach as a way to make available the implicit line that generative models appear to have learned from recordings, and subject it to human contemplation and reflection against existing accounts. Musicologists have offered many careful answers to this question, and we see our approach as a complement to their work, giving researchers a new kind of tool with which to gather evidence.

\section{Conclusion}
\label{sec:conclusion}
Prior to Edison's phonograph in the late 19th century, works were typically the only part of music that endured in the Western world. Performances were fleeting, surviving only in written accounts or in new renditions skilled listeners could play on their home pianos. With recording, we reversed this, preserving performances in all of their nuance and making their variations available for all manner of study. Indeed, our modern world of recordings has grown so vast that it seems to exceed our capacity for such study. Who could analyze and compare every recording of the Goldberg Variations, when tracing all the differences between Glenn Gould's two famous versions is challenging enough? In this paper, we propose that generative models can assist us with this endeavor. In order to generate music, these models learn predictive structure from large collections of recordings, and with methods like ours, we can inspect this structure and use it to learn about variation at a scale beyond our manual capacity to examine. We hope that, in the long term, this kind of analysis can enrich, rather than replace, our fundamentally human body of musical knowledge and creative practice.

\section*{Acknowledgments}
JC was supported by the Stiftung der Deutschen Wirtschaft (sdw) and the Rohde-Stiftung during his research stay at MIT. MC is supported by a fellowship from ``la Caixa'' Foundation (ID 100010434) with code LCF/BQ/EU23/12010079.  The authors acknowledge the MIT Office of Research Computing and Data for providing high performance computing resources that have contributed to the research results reported within this paper. We thank Anna Huang for useful feedback and supportive comments.

\bibliography{refs}
\bibliographystyle{apalike2}


\newpage
\appendix

\section{Corpora, preprocessing, and augmentations}
\label{app:preprocessing}
\label{app:licensing}
\label{app:augmentations}

\paragraph{Corpus construction.} All three corpora share one selection rule: candidate recordings are collected by public-platform API search, screened by an LLM-based metadata validation stage with genre-specific acceptance criteria (strictest for Classical, which rejects arrangements, transcriptions, instrumentation changes, and movement mismatches), filtered to a minimum public view count of $10{,}000$, and the top-100 works of each corpus are then filled to 10 recordings per work, giving exactly $1{,}000$ recordings per corpus. Recordings with low audio quality and, in Classical, recordings of unusual length for their work are dropped, leaving 956 Classical, 996 Jazz, and 1{,}000 Pop Covers recordings. Work metadata is normalized, alias-matched, duplicate-checked, and spot-audited before training. Performer labels are evaluation-only.

\paragraph{Preprocessing.} Each track is downmixed to mono, resampled to 32~kHz, loudness-normalized to a project-specific target of $-18$~LUFS using the EBU~R128 loudness measure \citep{ebu2011r128}, and trimmed with a PANN-based \citep{kong2020pann} onset/offset detector. Trimmed audio is split into non-overlapping 10-second windows; short final windows are zero-padded.

\paragraph{Licensing.} We release only metadata, trained models, and feature labels; raw audio is not redistributed. The recordings of all three corpora, Classical, Jazz, and Pop Covers, are publicly accessible YouTube uploads, almost all under YouTube's standard license, used here for non-commercial research. Table~\ref{tab:license-posture} summarizes the licenses of the main external assets.

\begin{table}[h]
    \centering
    \caption{External assets and their licenses. ``No raw audio release'' means the release contains metadata, manifests, trained models, and feature labels, but excludes downloaded source recordings.}
    \label{tab:license-posture}
    \footnotesize
    \setlength{\tabcolsep}{3pt}
    \renewcommand{\arraystretch}{1.08}
    \begin{tabular}{@{}p{0.22\linewidth}p{0.25\linewidth}p{0.45\linewidth}@{}}
        \toprule
        Asset & Role & License / release terms \\
        \midrule
        MusicGen-Large / AudioCraft & Frozen activation source and generation backbone & MusicGen model weights are released under CC-BY-NC 4.0; the AudioCraft code is released under MIT. \\
        Magenta RealTime~2 & Second frozen activation source and generation backbone & Model weights are released under CC-BY 4.0 and the code under Apache-2.0; the model card's usage terms prohibit generating content that infringes the rights of others. \\
        MERT-v1-330M & Same-work pair mining and steering metric & Model card license: CC-BY-NC 4.0. \\
        LAION CLAP (\texttt{larger\_clap\_music}) & Dense baseline and secondary audio-similarity check & Model card license: Apache-2.0. \\
        Music Flamingo & Audio captioning for feature autointerpretation & Model card terms: NVIDIA OneWay Noncommercial License; portions of dataset generation are also subject to the Qwen Research License and OpenAI Terms of Use. \\
        Classical metadata & Classical work and movement curation & Wikidata structured data is CC0; MusicBrainz core data is CC0 and supplementary data is CC BY-NC-SA 3.0. IMSLP pages are used only for work/movement cleanup; no IMSLP score files or raw audio are redistributed. \\
        Jazz metadata & Jazz-standard work list and performer overlay & Public iReal Pro forum material is used as a work-identification seed; the release excludes lead sheets and raw audio, and contains normalized work/performance metadata and derived representations only. \\
        Pop Covers (SHS100K) metadata & Cover-family metadata and public URL seed & Public GitHub metadata repository for SHS100K; no standalone repository license was identified. We cite the dataset source and do not redistribute raw YouTube audio. \\
        Public audio recordings & Source recordings for all three corpora & Cached locally for research use subject to source availability and terms; no raw source recordings are included in the paper release. \\
        \bottomrule
    \end{tabular}
\end{table}

\paragraph{Augmentations.} The $z_j$ positive view is an identity-preserving acoustic perturbation of the anchor audio. We use three deterministic augmentation slots, each seeded by a BLAKE2b hash of the window identifier, the slot index $s$, and a global seed, so resumed runs and diagnostic re-renders see the same positive view. Exact severity ranges live in the released YAML config; Table~\ref{tab:augslots} records only the operation families needed to interpret the method.

\begin{table}[h]
    \centering
    \caption{Composite augmentation slots used to form $z_j$ positives. All slots are applied before backbone inference and preserve the underlying take.}
    \label{tab:augslots}
    \small
    \begin{tabular}{@{}l p{0.72\linewidth}@{}}
        \toprule
        Slot & Operation families \\
        \midrule
        \texttt{codec\_chain\_damage} & Room and microphone response, EQ, bandwidth limiting, additive noise, small temporal jitter, lossy codec roundtrip, dynamic compression, soft clipping. \\
        \texttt{bad\_upload} & Milder room/microphone coloration, EQ, bandwidth limiting, additive noise, small temporal jitter, dynamic compression. \\
        \texttt{hard\_composite} & Stronger room/microphone coloration, EQ, bandwidth limiting, additive noise, temporal jitter, dynamic compression, soft clipping. \\
        \bottomrule
    \end{tabular}
\end{table}

The augmentations change low-level recording conditions without changing the player, take, timing microstructure, articulation, or ornamentation. They therefore define the positive pair for $z_j$; same-work different-recording pivots define its negatives. Within each batch, the anchor's 16 same-work windows from the other four sampled recordings are ranked by MERT cosine similarity, and the top $\kappa_i^+=4$ form the pivot bag. Under this policy every anchor window in all three corpora has at least one same-work different-recording candidate, so pair coverage is 100\% and no anchor is masked out of the contrastive terms in practice.

\section{Training objectives and hyperparameters}
\label{app:training}

Both contrastive objectives instantiate $\mathcal{L}_{\mathrm{NCE}}$ of \S\ref{sec:method-losses} on $L_2$-normalized window codes at temperature $\tau = 0.1$. For $\mathcal{L}_{z_i}$ the positive bag holds the top four same-work different-recording pivots and the negative bag holds 64 different-work windows; for $\mathcal{L}_{z_j}$ the positive is a single augmented copy of the anchor and the negative bag holds four of the same mined pivots. The same pivots therefore pull $z_i$ together and push $z_j$ apart, creating the branch specialization. In the released code, the model is in \texttt{dcsae/model.py}, the batch sampler in \texttt{dcsae/sampler.py}, and the losses, including the swap term, in \texttt{dcsae/train.py}.

DC-SAE training uses the same token-level recipe across all three datasets and both backbones, on non-overlapping 10~s windows. Table~\ref{tab:traincfg} reports the paper-level settings needed to reproduce the objective, model scale, and sampler contract; run-bookkeeping fields are omitted. All reported MusicGen models use the step-15{,}000 checkpoint of a 20{,}000-step schedule. All reported Magenta RealTime~2 models use the step-7{,}500 checkpoint of a 15{,}000-step schedule whose first 5{,}000 steps are a reconstruction-only warm start. A warm start is a full continuation: training resumes from the warm-start checkpoint with its optimizer state and step counter, so burn-in, ramps, and the swap start count global steps. The Magenta RealTime~2 contrastive weight, swap cap, and step 7{,}500 were chosen on Jazz with the held-out work-classification probe that Table~\ref{tab:mrt2-probes} reports (7{,}500, the end of the contrastive ramp, was the only checkpoint where $z_i$ led $z_j$; the order flips by step 12{,}500) and then applied unchanged to Classical and Pop Covers, so the Magenta RealTime~2 Jazz cells are not independent of this choice.

\begin{table}[h]
    \centering
    \caption{DC-SAE training hyperparameters for the two backbone configurations. A single value spanning both columns applies to both.}
    \label{tab:traincfg}
    \small
    \setlength{\tabcolsep}{4pt}
    \renewcommand{\arraystretch}{1.08}
    \begin{tabular}{@{}p{0.30\linewidth}p{0.31\linewidth}p{0.31\linewidth}@{}}
        \toprule
        Hyperparameter & MusicGen-Large & Magenta RealTime~2 \\
        \midrule
        Backbone activation & layer 24 (of 48) residual stream & layer 15 (of 20) residual stream \\
        Activation dimension $d$ & 2048 & 3072 \\
        Window length / hop & \multicolumn{2}{p{0.62\linewidth}@{}}{\centering 10~s / 10~s, non-overlapping} \\
        Tokens per window & 501 (start + 500 frames, 50~Hz) & 250 (start + 249 frames, 25~Hz) \\
        Token subsampling & \multicolumn{2}{p{0.62\linewidth}@{}}{\centering 100 positions per sampled window, one drawn in each of 100 equal strata} \\
        Window-code pooling & \multicolumn{2}{p{0.62\linewidth}@{}}{\centering mean of post-ReLU activations over the 100 positions, then TopK} \\
        Branch dictionary width $m$ & \multicolumn{2}{p{0.62\linewidth}@{}}{\centering 32{,}768 (each branch)} \\
        Sparsity (TopK) & \multicolumn{2}{p{0.62\linewidth}@{}}{\centering $k = 50$ per branch} \\
        Decoder shared & yes; $\mathbb{R}^{65{,}536} \to \mathbb{R}^{2048}$ & yes; $\mathbb{R}^{65{,}536} \to \mathbb{R}^{3072}$ \\
        Decoder columns & \multicolumn{2}{p{0.62\linewidth}@{}}{\centering unit norm, renormalized after every step; gradient projected orthogonal to each column} \\
        Decoder bias init & \multicolumn{2}{p{0.62\linewidth}@{}}{\centering geometric median of 4{,}096 training tokens (32 windows $\times$ 128 positions)} \\
        Parameter count & 268.5M total & 402.7M total \\
        Optimizer & \multicolumn{2}{p{0.62\linewidth}@{}}{\centering AdamW \citep{loshchilov2019decoupled}, $\beta_1 = 0.0$, $\beta_2 = 0.999$, $\epsilon = 10^{-8}$} \\
        Learning rate & \multicolumn{2}{p{0.62\linewidth}@{}}{\centering $1 \times 10^{-4}$, constant (no schedule)} \\
        Weight decay & \multicolumn{2}{p{0.62\linewidth}@{}}{\centering $0.01$, encoder weights only} \\
        Gradient clipping & \multicolumn{2}{p{0.62\linewidth}@{}}{\centering global norm 1.0} \\
        Precision; seed & \multicolumn{2}{p{0.62\linewidth}@{}}{\centering FP32 (no TF32); seed 42 for initialization and batch sampling} \\
        Hierarchical batch shape & \multicolumn{2}{p{0.62\linewidth}@{}}{\centering $g=16$ works, $p=5$ performances/work, $r=4$ windows/performance} \\
        Sampled base tokens per step & \multicolumn{2}{p{0.62\linewidth}@{}}{\centering 32{,}000 tokens ($16 \times 5 \times 4$ windows, 100 token positions/window)} \\
        Total steps & 20{,}000 & 15{,}000 \\
        Reported checkpoint & step 15{,}000 & step 7{,}500 \\
        Warm start & Classical / Pop Covers: from scratch; Jazz: 1{,}000-step reconstruction-only warm start & 5{,}000-step reconstruction-only checkpoint \\
        Burn-in (reconstruction only) & 1{,}000 steps & 5{,}000 steps \\
        Contrastive ramp & 1{,}000 steps linear & 2{,}500 steps linear \\
        Final $\alpha_i = \alpha_j$ & 8.0 & 500 \\
        Swap target share & \multicolumn{2}{p{0.62\linewidth}@{}}{\centering 0.20 of the base objective} \\
        Swap weight cap & 200 & 800 \\
        Swap schedule & \multicolumn{2}{p{0.62\linewidth}@{}}{\centering starts at end of burn-in; 50 calibration steps; 500-step linear ramp} \\
        Swap loss-share cap & 0.25 of base objective & 0.20 of base objective \\
        Contrastive temperatures & \multicolumn{2}{p{0.62\linewidth}@{}}{\centering $\tau_i = \tau_j = 0.1$} \\
        $z_i$ positive bag size $\kappa_i^+$ & \multicolumn{2}{p{0.62\linewidth}@{}}{\centering top 4 by MERT cosine of the anchor's 16 in-batch same-work windows from other recordings} \\
        $z_i$ negative bag size $k_i^-$ & \multicolumn{2}{p{0.62\linewidth}@{}}{\centering 64 in-batch windows of the other 15 works, round-robin over works and recordings} \\
        $z_j$ positive source & \multicolumn{2}{p{0.62\linewidth}@{}}{\centering the anchor's augmented copy; one of the 3 fixed augmentation slots, drawn per anchor} \\
        $z_j$ negative bag size $k_j^-$ & \multicolumn{2}{p{0.62\linewidth}@{}}{\centering the same 4 pivots as the $z_i$ positive bag} \\
        \bottomrule
    \end{tabular}
\end{table}

$\mathcal{L}_{\mathrm{swap}}$ is a per-coordinate mean (the $1/(Td)$ factor) while $\mathcal{L}_{\mathrm{rec}}$ is feature-summed, roughly a factor $d$ apart; the weights and caps below are stated in that convention, and the adaptive weight absorbs the scale difference. The adaptive swap weight $\alpha_{\mathrm{swap}}$ tracks exponential moving averages (decay 0.98) of the base objective $\mathcal{L}_{\mathrm{rec}} + \alpha_i \mathcal{L}_{z_i} + \alpha_j \mathcal{L}_{z_j}$ and of the raw swap loss, and sets $\alpha_{\mathrm{swap}} = \min(0.20 \cdot \bar{\mathcal{L}}_{\mathrm{base}} / \bar{\mathcal{L}}_{\mathrm{swap}},\ \alpha_{\max}) \cdot \rho(t)$, where $\alpha_{\max}$ is the per-backbone weight cap and $\rho(t)$ ramps linearly from 0 to 1 over 500 steps after a 50-step calibration phase; the weighted term is further rescaled if it exceeds the loss-share cap times the base objective. The work centroid is computed over the in-batch windows of each work (up to $p \times r = 20$) and is not backpropagated through.

The two backbones differ in nominal contrastive weight because the reconstruction losses live on very different scales: the layer-15 Magenta RealTime~2 residual stream has a per-token variance roughly three orders of magnitude above MusicGen's layer 24, while the cosine-normalized contrastive losses are scale-free, so the nominal weight must rise with the reconstruction scale to exert comparable pressure. In a gradient-share calibration at step 5{,}000, the $z_i$ encoder's share of the clipped gradient is 73\% for MusicGen at weight 8; on Magenta RealTime~2 it is 56\% at weight 500 (the weight we use, chosen on the probe as described above), 77\% at 1{,}000, and 99.7\% at a naive variance-ratio transfer ($\sim$8{,}000), which monopolizes the gradient signal.

Each model trains on a single NVIDIA H200 GPU with the token-level AdamW recipe above; compute resources for all pipeline stages are in Appendix~\ref{app:compute}.

\section{Compute and release}
\label{app:compute}
\label{app:release-repro}

All reported DC-SAE models are trainable on a single NVIDIA H200 GPU. We used up to eight GPUs concurrently as independent one-GPU jobs for different datasets, sweeps, activation extraction, steering generations, or autointerpretation jobs; the method does not require multi-GPU training for a single model. Table~\ref{tab:compute} reports the resource class used for the main stages.

\begin{table}[h]
    \centering
    \caption{Compute resources used to reproduce the paper experiments. GPU stages use one GPU per job; concurrent GPU jobs reduce turnaround time but are not required by the method.}
    \label{tab:compute}
    \small
    \setlength{\tabcolsep}{4pt}
    \renewcommand{\arraystretch}{1.08}
    \begin{tabular}{@{}p{0.25\linewidth}p{0.24\linewidth}p{0.41\linewidth}@{}}
        \toprule
        Stage & Worker class & Notes \\
        \midrule
        Preprocessing and metadata validation & CPU & Audio download, trimming, metadata normalization, duplicate checks, and validation overlays. \\
        Backbone activation extraction & 1 NVIDIA L40S (48 GB) & Extracts MusicGen layer-24 and Magenta RealTime~2 layer-15 residual activations from 10 s windows; jobs can be sharded by dataset or split. \\
        DC-SAE training & 1 NVIDIA H200 GPU & Each dataset model trains with the schedules and hyperparameters in Table~\ref{tab:traincfg}: about 12--13.5~h per 20k-step MusicGen run ($\approx$10~h to the reported 15k) and 9--10~h per Magenta RealTime~2 run after its 5k-step warm start (whose Jazz run used an H100). The released training code peaks at 28--35 GiB of GPU memory. \\
        Probe, prevalence, and dashboard analytics & CPU & Computes held-out probes, feature-prevalence summaries, gallery metadata, and paper tables. \\
        Steering and autointerpretation & 1 NVIDIA H200 GPU & Runs 10 s MusicGen and Magenta RealTime~2 continuations, Music Flamingo captioning, and feature-label support checks. \\
        \bottomrule
    \end{tabular}
\end{table}

\paragraph{Release and reproducibility.} The full code used for the paper is linked open-source at \url{https://sahaslab.com/dcsae} (MIT license), together with its configurations, split manifests and dataset metadata, and scripts that regenerate the reported probe tables from the released models. The six trained DC-SAE checkpoints and their feature labels are released on Hugging Face (\url{https://huggingface.co/chen-jan/dcsae-musicgen}, \url{https://huggingface.co/chen-jan/dcsae-mrt2}) under the non-commercial terms of their upstream models. The release does not include raw downloaded audio or derived activations; the code rebuilds both from the source metadata where the original source terms permit it.

\section{Feature prevalence}
\label{app:prevalence}

A sparse dictionary is auditable only in a middle band of prevalence: a feature that fires on nearly every window carries little differential information, and a feature that fires on a handful of windows has too little support for a label. We therefore count a feature as \emph{retained} when its window-level active prevalence lies strictly between 1\% and 25\%, the band the labelling pipeline uses to admit candidates. Table~\ref{tab:prevalence} reports retained counts per branch for the six reported models.

\begin{table}[h]
    \centering
    \caption{Retained features per branch for the six reported models, out of $32{,}768$ features per branch. A feature is retained when its window-level active prevalence falls strictly between 1\% and 25\%. ``Active'' counts features across both branches (of $65{,}536$) that fire at all on the evaluation windows.}
    \label{tab:prevalence}
    \small
    \setlength{\tabcolsep}{6pt}
    \begin{tabular}{@{}l l c c c c@{}}
        \toprule
        Backbone & Corpus & Active & Retained $z_i$ & Retained $z_j$ & Retained total \\
        \midrule
        MusicGen & Classical  & 30{,}217 & 855 & 720 & 1{,}575 \\
                 & Jazz       & 33{,}903 & 458 & 650 & 1{,}108 \\
                 & Pop Covers & 37{,}655 & 533 & 622 & 1{,}155 \\
        \addlinespace[1pt]
        MRT2     & Classical  & 15{,}900 & 615 & 588 & 1{,}203 \\
                 & Jazz       & 19{,}785 & 601 & 579 & 1{,}180 \\
                 & Pop Covers & 20{,}737 & 656 & 531 & 1{,}187 \\
        \bottomrule
    \end{tabular}
\end{table}

DC-SAE places more dictionary mass in that auditable band than the matched reconstruction-only control. On MusicGen the control retains $829$, $699$, and $695$ features on Classical, Jazz, and Pop Covers, against $1{,}666$, $1{,}146$, and $1{,}224$ for the contrastive model, a factor of $2.01$, $1.64$, and $1.76$. That comparison was computed on the contrastive variant trained without the centroid-swap term, so it characterizes the contrastive objective rather than the exact models reported in Table~\ref{tab:probes}. The two arms are close in absolute terms, for instance $1{,}666$ retained on Classical without the swap term against $1{,}575$ with it, but no matched control was trained alongside the swap arm, so the ratio is not recomputed there.

The two branches also use their dictionaries differently. In the same prevalence pass the identity branch keeps most features alive, with $4{,}000$ to $11{,}000$ of $32{,}768$ dead and a long rare tail, while the variation branch drives $20{,}000$ to $24{,}000$ features to zero and concentrates activity on the survivors; the reconstruction-only control is symmetric across the two branches. The retained counts in Table~\ref{tab:prevalence} do not support a uniform statement about which branch is larger: MusicGen leans toward $z_i$ on Classical and toward $z_j$ on Jazz and Pop Covers, while Magenta RealTime~2 is close to symmetric on Classical and Jazz and mildly $z_i$-leaning on Pop Covers.

\section{Layer ablation}
\label{app:layer-ablation}

All reported MusicGen models read the layer-24 residual stream. To test whether the branch separation is a property of the objective rather than of that one depth, we retrained a similar recipe at five residual-stream depths, layers 2, 12, 24, 36, and 46, following the depth scheme used by prior SAE work on MusicGen \citep{singh2026discovering}, and re-ran the probe suite at each depth. Layer 24 is the mid-depth reference used everywhere else in the paper. Table~\ref{tab:layer-ablation} reports balanced accuracy averaged over Classical, Jazz, and Pop Covers, on 10\,s windows at step $15{,}000$ and clean audio.

Blocks (b) and (c) both ask whether two windows of one work come from the same recording, but they answer with different machinery and are not interchangeable. Block (b) is the trained pair probe of Table~\ref{tab:probe-methods}, fitted on pair features and reported here only; block (c) scores the same pairs with a single cosine-similarity threshold chosen per split and fits nothing, and it is the metric of Table~\ref{tab:robustness}(a). Their $z_i$ columns move in opposite directions with depth: the fitted probe falls from $0.691$ at layer 2 to $0.589$ at layer 46, while the threshold score rises from $0.661$ to $0.710$.

\begin{table}[h]
    \centering
    \caption{Layer ablation on MusicGen: balanced accuracy averaged over the three corpora, 10\,s windows, step $15{,}000$, clean audio. \emph{(a)} work classification on the held-out transfer evaluation, held-out re-uploads excluded as in Table~\ref{tab:probes}(a); \emph{(b)} the trained same-recording pair probe, reported only here; \emph{(c)} the same question scored by verification, a per-split cosine-similarity threshold with no classifier fitted, which is the metric of Table~\ref{tab:robustness}(a); \emph{(d)} cross-work performer classification, whose chance level is the three-corpus average of $1/39$, $1/77$, and $1/68$. Layer 24 is the depth used in the rest of the paper. Bold marks the per-row best within each block.}
    \label{tab:layer-ablation}
    \footnotesize
    \setlength{\tabcolsep}{3pt}
    \begin{tabular*}{\linewidth}{@{\extracolsep{\fill}} l ccc ccc ccc ccc @{}}
        \toprule
        & \multicolumn{3}{c}{(a) Work class.} & \multicolumn{3}{c}{(b) Same-rec.\ probe} & \multicolumn{3}{c}{(c) Same-rec.\ verif.} & \multicolumn{3}{c}{(d) Performer} \\
        \cmidrule(lr){2-4} \cmidrule(lr){5-7} \cmidrule(lr){8-10} \cmidrule(lr){11-13}
        Layer & $z_i$ & $z_j$ & $[z_i;z_j]$ & $z_i$ & $z_j$ & $[z_i;z_j]$ & $z_i$ & $z_j$ & $[z_i;z_j]$ & $z_i$ & $z_j$ & $[z_i;z_j]$ \\
        \midrule
        2        & \textbf{0.261} & 0.249 & 0.259 & 0.691 & \textbf{0.770} & 0.744 & 0.661 & 0.694 & \textbf{0.698} & 0.149 & 0.174 & \textbf{0.187} \\
        12       & \textbf{0.375} & 0.287 & 0.344 & 0.610 & \textbf{0.820} & 0.687 & 0.676 & 0.749 & \textbf{0.750} & 0.174 & \textbf{0.317} & \textbf{0.317} \\
        24       & \textbf{0.482} & 0.358 & 0.454 & 0.570 & \textbf{0.746} & 0.608 & 0.693 & 0.747 & \textbf{0.749} & 0.199 & 0.307 & \textbf{0.308} \\
        36       & \textbf{0.441} & 0.318 & 0.418 & 0.593 & \textbf{0.714} & 0.635 & 0.718 & 0.751 & \textbf{0.753} & 0.215 & \textbf{0.352} & 0.340 \\
        46       & 0.382 & 0.331 & \textbf{0.385} & 0.589 & \textbf{0.711} & 0.624 & 0.710 & 0.738 & \textbf{0.741} & 0.198 & 0.331 & \textbf{0.339} \\
        \midrule
        Chance & \multicolumn{3}{c}{$0.020$} & \multicolumn{3}{c}{$0.500$} & \multicolumn{3}{c}{$0.500$} & \multicolumn{3}{c}{$0.018$} \\
        \bottomrule
    \end{tabular*}
\end{table}

At every depth from 12 to 46 the identity branch leads the variation branch on work classification, and the variation branch leads the identity branch on all three variation probes, so the dissociation is a property of the objective and not of the chosen depth. Layer 24 gives the strongest work-classification cell ($z_i$ at $0.482$); layers 36 and 46 trade some of that for higher performer scores ($z_j$ at $0.352$ and $0.331$ against $0.307$ at layer 24), while their same-recording scores stay within $0.035$ of layer 24. Only layer 2 degrades: the work-classification gap between branches collapses to $0.012$ there ($0.261$ versus $0.249$), which is what an early residual stream without settled work-level structure should look like. The layer-24 row is the reported MusicGen model, trained under a different schedule from the sweep runs at the other four depths; its work-classification block equals the three-corpus means of Table~\ref{tab:probes}(a) ($0.482$, $0.358$, $0.454$), its performer block equals those of Table~\ref{tab:robustness}(b) ($0.199$, $0.307$, $0.308$), and its threshold block (c) matches the MusicGen block-(a) means of Table~\ref{tab:robustness} to within $0.001$ ($z_i$ $0.693$ against $0.693$, $z_j$ $0.747$ against $0.748$, $[z_i;z_j]$ $0.749$ against $0.750$). That residual difference is a split convention rather than rounding: the sweep scores the test split alone, while the main-text tables average the validation and test splits. Block (b), the trained pair probe, is reported only here.

\section{Centroid-swap ablation}
\label{app:swap-ablation}

Table~\ref{tab:swap-ablation} compares the MusicGen models of record against matched arms trained without the centroid-swap term, under the paper's evaluation protocol at step $15{,}000$. The Pop Covers pair differs only in the swap term; the Jazz pair additionally shares the same $1{,}000$-step reconstruction-only warm start; the Classical no-swap arm branches from the swap arm's step-$1{,}000$ reconstruction-only checkpoint, before either contrastive or swap terms activate. All pairs share the seed, sampler, contrastive weights, and schedule, and all comparisons are single-seed.

\begin{table}[tbp]
    \centering
    \caption{Centroid-swap ablation on MusicGen at step $15{,}000$: model of record (swap) versus a matched arm without the swap term (no swap). Verification rows use a per-split cosine-similarity threshold, as in the main tables. Branch AUC is five-fold logistic-regression AUC separating identity-branch from variation-branch rows of the decoder (encoder) matrix, over retained features. Work classification excludes held-out re-uploads as in Table~\ref{tab:probes}(a). Validation reconstruction is token-level MSE on the full validation split (lower is better); retained features counts both branches in the $1$--$25\%$ prevalence band.}
    \label{tab:swap-ablation}
    \footnotesize
    \setlength{\tabcolsep}{3pt}
    \begin{tabular*}{\linewidth}{@{\extracolsep{\fill}} l l c c c c c c @{}}
        \toprule
        & & \multicolumn{2}{c}{Classical} & \multicolumn{2}{c}{Jazz} & \multicolumn{2}{c}{Pop Covers} \\
        \cmidrule(lr){3-4} \cmidrule(lr){5-6} \cmidrule(lr){7-8}
        Evaluation & Repr. & swap & no swap & swap & no swap & swap & no swap \\
        \midrule
        Work classification            & $z_i$ & 0.899 & \textbf{0.903} & \textbf{0.174} & 0.157 & 0.372 & \textbf{0.376} \\
        Work classification            & $z_j$ & \textbf{0.723} & 0.664 & 0.106 & 0.106 & \textbf{0.244} & 0.240 \\
        Unseen-work verification       & $z_i$ & \textbf{0.912} & 0.911 & 0.610 & \textbf{0.617} & 0.728 & \textbf{0.733} \\
        Same-recording verification    & $z_j$ & 0.667 & \textbf{0.671} & 0.785 & \textbf{0.788} & 0.792 & 0.792 \\
        Same-recording verif.\ (aug) & $z_j$ & 0.649 & \textbf{0.655} & 0.751 & 0.751 & 0.746 & \textbf{0.750} \\
        Cross-work performer           & $z_j$ & 0.269 & \textbf{0.315} & 0.341 & \textbf{0.351} & 0.311 & \textbf{0.326} \\
        \midrule
        Decoder branch AUC             & both  & \textbf{0.929} & 0.714 & 0.929 & \textbf{0.959} & \textbf{0.919} & 0.862 \\
        Encoder branch AUC             & both  & 0.944 & \textbf{0.953} & \textbf{0.966} & 0.964 & \textbf{0.957} & 0.940 \\
        \midrule
        Validation reconstruction      & --    & \textbf{6.85} & 6.89 & 7.41 & \textbf{7.33} & 7.63 & \textbf{7.57} \\
        Retained features              & both  & 1{,}575 & 1{,}666 & 1{,}108 & 1{,}146 & 1{,}155 & 1{,}224 \\
        \bottomrule
    \end{tabular*}
\end{table}

The clearest benefit of the swap term is in decoder geometry, the property \S\ref{sec:results-geometry} visualizes. Without the swap term, the separability of the two decoder dictionaries collapses on Classical ($0.714$ against $0.929$ with it) and drops on Pop Covers ($0.862$ against $0.919$); on Jazz both arms are already high. Encoder rows separate well in both arms, so the swap term specifically shapes the decoder dictionary, which is the object the feature galleries and interventions read. Probe-level effects are smaller and mixed: the verification rows move by at most $0.007$ either way; the no-swap arm is ahead on the clean performer probe on all three corpora (by $0.046$, $0.010$, and $0.015$), while the swap term raises $z_j$ work classification on Classical by $0.059$, that is, more work identity in the variation branch; validation reconstruction is slightly better with the swap term on Classical and slightly worse on Jazz and Pop Covers; and the retained-feature count is $3$--$6\%$ lower with the swap term (Appendix~\ref{app:prevalence}). We keep the term because it organizes the decoder dictionary by branch and makes reconstruction depend on the factorization by construction (\S\ref{sec:method-losses}); the probe-level results do not depend on it.

Table~\ref{tab:val-recon} reports the comparison \S\ref{sec:results-quant} summarizes: validation reconstruction for each contrastive model of record against its matched reconstruction-only control, on both backbones. Five of the six cells sit within $2.5\%$ in either direction; MusicGen on Jazz is the exception, reconstructing $7.3\%$ worse.

\begin{table}[tbp]
    \centering
    \caption{Validation reconstruction (token-level MSE, lower is better) on the full validation split (every window of the ten validation works, 100 fixed token positions each): contrastive DC-SAE against its matched reconstruction-only control. MSE scales are not comparable across backbones; the MRT2 control is the step-5{,}000 reconstruction-only model, as in Tables~\ref{tab:mrt2-probes} and~\ref{tab:mrt2-robustness}. Positive $\Delta$ means the contrastive model reconstructs worse.}
    \label{tab:val-recon}
    \footnotesize
    \begin{tabular}{l l r r r}
        \toprule
        Backbone & Corpus & DC-SAE & Vanilla SAE & $\Delta$ \\
        \midrule
        MusicGen & Classical  & 6.85 & 6.68 & $+2.5\%$ \\
        MusicGen & Jazz       & 7.41 & 6.90 & $+7.3\%$ \\
        MusicGen & Pop Covers & 7.63 & 7.70 & $-1.0\%$ \\
        \midrule
        MRT2     & Classical  & 10{,}429 & 10{,}241 & $+1.8\%$ \\
        MRT2     & Jazz       & 10{,}584 & 10{,}402 & $+1.7\%$ \\
        MRT2     & Pop Covers & 13{,}308 & 12{,}991 & $+2.4\%$ \\
        \bottomrule
    \end{tabular}
\end{table}

\section{Raw residual-stream baseline}
\label{app:residual}

The raw residual stream that DC-SAE reads from (MusicGen layer 24, Magenta RealTime~2 layer 15) is a strong but non-interpretable baseline. It is a dense representation that carries every difference between two recordings at once, including recording quality alongside performance variation, so it is inherently more complete than any single sparse code, but it offers no named features to inspect or steer. Tables~\ref{tab:probes-residual} and~\ref{tab:robustness-residual} repeat the MusicGen tables of the main text with the residual column; the Magenta RealTime~2 per-corpus tables in Appendix~\ref{app:mrt2} include it as well. On MusicGen, $z_i$ leads the residual on every work-identity row, and $z_j$ or $[z_i;\,z_j]$ leads it on every same-recording verification row, by $0.016$--$0.025$ on clean audio and $0.045$--$0.054$ under held-out augmentation, so the variation code degrades less under recording and channel shift than the residual it reads from. The residual is best at cross-work performer prediction on Jazz and Pop Covers. On Magenta RealTime~2 the residual leads work classification narrowly (macro average $0.440$ against $0.435$ for $z_i$), same-recording verification ($0.791$), and performer prediction ($0.373$), while $z_i$ leads unseen-work verification ($0.737$ against $0.631$).

\begin{table}[h]
    \centering
    \caption{Table~\ref{tab:probes} with the raw layer-24 residual-stream baseline (``Residual''). Columns, protocols, and marking as in the main text.}
    \label{tab:probes-residual}
    \footnotesize
    \setlength{\tabcolsep}{4pt}
    \begin{tabular*}{\linewidth}{@{\extracolsep{\fill}} l c c c c c c c @{}}
        \toprule
        & \multicolumn{4}{c}{Baselines} & \multicolumn{3}{c}{DC-SAE} \\
        \cmidrule(lr){2-5} \cmidrule(lr){6-8}
        Corpus & CLAP & MERT & Residual & Vanilla SAE & $z_i$ & $z_j$ & $[z_i;\,z_j]$ \\
        \midrule
        \multicolumn{8}{l}{\textit{(a) Work classification, held-out transfer (chance $0.020$)}} \\
        \midrule
        Classical    & 0.113 & 0.727 & 0.849 & 0.735 & \textbf{0.899} & 0.723 & \underline{0.887} \\
        Jazz         & 0.038 & 0.047 & \underline{0.127} & 0.114 & \textbf{0.174} & 0.106 & 0.114 \\
        Pop Covers   & 0.040 & 0.148 & 0.304 & 0.232 & \textbf{0.372} & 0.244 & \underline{0.360} \\
        \midrule
        \multicolumn{8}{l}{\textit{(b) Unseen-work verification (chance $0.500$)}} \\
        \midrule
        Classical    & 0.710 & 0.846 & 0.843 & 0.808 & \textbf{0.912} & 0.813 & \underline{0.852} \\
        Jazz         & 0.529 & 0.559 & 0.566 & 0.568 & \textbf{0.610} & 0.565 & \underline{0.571} \\
        Pop Covers   & 0.565 & 0.584 & 0.607 & 0.620 & \textbf{0.728} & 0.620 & \underline{0.635} \\
        \bottomrule
    \end{tabular*}
\end{table}

\begin{table}[h]
    \centering
    \caption{Table~\ref{tab:robustness} with the raw layer-24 residual-stream baseline (``Residual''). Columns, protocols, and marking as in the main text.}
    \label{tab:robustness-residual}
    \footnotesize
    \setlength{\tabcolsep}{4pt}
    \begin{tabular*}{\linewidth}{@{\extracolsep{\fill}} l c c c c c c c @{}}
        \toprule
        & \multicolumn{4}{c}{Baselines} & \multicolumn{3}{c}{DC-SAE} \\
        \cmidrule(lr){2-5} \cmidrule(lr){6-8}
        Corpus & CLAP & MERT & Residual & Vanilla SAE & $z_i$ & $z_j$ & $[z_i;\,z_j]$ \\
        \midrule
        \multicolumn{8}{l}{\textit{(a) Same-recording verification (chance $0.500$)}} \\
        \midrule
        Classical         & 0.554 & 0.600 & 0.642 & 0.619 & 0.571 & \textbf{0.667} & \underline{0.661} \\
        Classical (aug)   & 0.533 & 0.566 & 0.604 & 0.578 & 0.555 & \textbf{0.649} & \underline{0.646} \\
        Jazz              & 0.636 & 0.754 & 0.773 & 0.720 & 0.754 & \underline{0.785} & \textbf{0.789} \\
        Jazz (aug)        & 0.576 & 0.683 & 0.704 & 0.655 & 0.663 & \underline{0.751} & \textbf{0.753} \\
        Pop Covers        & 0.657 & 0.750 & 0.778 & 0.741 & 0.754 & \underline{0.792} & \textbf{0.799} \\
        Pop Covers (aug)  & 0.580 & 0.676 & 0.697 & 0.653 & 0.678 & \underline{0.746} & \textbf{0.751} \\
        \midrule
        \multicolumn{8}{l}{\textit{(b) Cross-work performer probe, unseen works, clean audio (chance $0.013$--$0.026$)}} \\
        \midrule
        Classical         & 0.098 & 0.166 & \underline{0.252} & 0.185 & 0.150 & \textbf{0.269} & 0.245 \\
        Jazz              & 0.075 & 0.274 & \textbf{0.368} & 0.269 & 0.214 & 0.341 & \underline{0.353} \\
        Pop Covers        & 0.093 & 0.289 & \textbf{0.403} & 0.273 & 0.232 & 0.311 & \underline{0.326} \\
        \bottomrule
    \end{tabular*}
\end{table}

\section{Magenta RealTime~2: full per-corpus results}
\label{app:mrt2}

Tables~\ref{tab:mrt2-probes} and~\ref{tab:mrt2-robustness} report the full per-corpus Magenta RealTime~2 results that Table~\ref{tab:mrt2-transfer} macro-averages, in the same layout and with the same baseline columns as the MusicGen Tables~\ref{tab:probes} and~\ref{tab:robustness}. The vanilla SAE column is the step-$5{,}000$ reconstruction-only MRT2 model, and the residual column is the dense layer-15 activation baseline; CLAP and MERT are backbone-independent, so their values repeat the MusicGen tables.

\begin{table}[h]
    \centering
    \caption{Work identity on Magenta RealTime~2, per corpus, under the two evaluations of Table~\ref{tab:probes}: \emph{(a)} held-out transfer work classification (chance $0.020$; held-out re-uploads excluded as in Table~\ref{tab:probes}(a)) and \emph{(b)} unseen-work verification by a per-split cosine-similarity threshold with no classifier fitted (chance $0.500$). Bold marks the per-row best, underline the per-row second-best.}
    \label{tab:mrt2-probes}
    \footnotesize
    \setlength{\tabcolsep}{4pt}
    \begin{tabular*}{\linewidth}{@{\extracolsep{\fill}} l c c c c c c c @{}}
        \toprule
        & \multicolumn{4}{c}{Baselines} & \multicolumn{3}{c}{DC-SAE} \\
        \cmidrule(lr){2-5} \cmidrule(lr){6-8}
        Corpus & CLAP & MERT & Residual & Vanilla SAE & $z_i$ & $z_j$ & $[z_i;\,z_j]$ \\
        \midrule
        \multicolumn{8}{l}{\textit{(a) Work classification, held-out transfer (chance $0.020$)}} \\
        \midrule
        Classical    & 0.113 & 0.727 & \textbf{0.870} & 0.815 & \underline{0.857} & 0.798 & 0.849 \\
        Jazz         & 0.038 & 0.047 & \textbf{0.123} & 0.093 & \underline{0.119} & 0.093 & 0.110 \\
        Pop Covers   & 0.040 & 0.148 & \underline{0.328} & 0.288 & \underline{0.328} & 0.204 & \textbf{0.340} \\
        \midrule
        \multicolumn{8}{l}{\textit{(b) Unseen-work verification (chance $0.500$)}} \\
        \midrule
        Classical    & 0.710 & \underline{0.846} & 0.760 & 0.763 & \textbf{0.909} & 0.747 & 0.818 \\
        Jazz         & 0.529 & 0.559 & 0.552 & 0.577 & \textbf{0.617} & 0.569 & \underline{0.592} \\
        Pop Covers   & 0.565 & 0.584 & 0.580 & 0.577 & \textbf{0.685} & 0.579 & \underline{0.632} \\
        \bottomrule
    \end{tabular*}
\end{table}

\begin{table}[h]
    \centering
    \caption{Same-recording verification and cross-work performer probe on Magenta RealTime~2, per corpus, on clean audio, under the evaluations of Table~\ref{tab:robustness} (chance $0.500$ and $0.026$/$0.013$/$0.015$). Bold best, underline second-best per row.}
    \label{tab:mrt2-robustness}
    \footnotesize
    \setlength{\tabcolsep}{4pt}
    \begin{tabular*}{\linewidth}{@{\extracolsep{\fill}} l c c c c c c c @{}}
        \toprule
        & \multicolumn{4}{c}{Baselines} & \multicolumn{3}{c}{DC-SAE} \\
        \cmidrule(lr){2-5} \cmidrule(lr){6-8}
        Corpus & CLAP & MERT & Residual & Vanilla SAE & $z_i$ & $z_j$ & $[z_i;\,z_j]$ \\
        \midrule
        \multicolumn{8}{l}{\textit{(a) Same-recording verification (chance $0.500$)}} \\
        \midrule
        Classical         & 0.554 & 0.600 & \textbf{0.754} & 0.712 & 0.614 & \underline{0.724} & 0.703 \\
        Jazz              & 0.636 & 0.754 & \textbf{0.800} & 0.771 & 0.743 & 0.758 & \underline{0.776} \\
        Pop Covers        & 0.657 & 0.750 & \textbf{0.818} & 0.762 & 0.749 & 0.786 & \underline{0.801} \\
        \midrule
        \multicolumn{8}{l}{\textit{(b) Cross-work performer probe, unseen works, clean audio (chance $0.013$--$0.026$)}} \\
        \midrule
        Classical         & 0.098 & 0.166 & \textbf{0.292} & \underline{0.280} & 0.238 & 0.273 & 0.269 \\
        Jazz              & 0.075 & 0.274 & \textbf{0.401} & \underline{0.371} & 0.269 & 0.328 & 0.348 \\
        Pop Covers        & 0.093 & \underline{0.289} & \textbf{0.427} & 0.260 & 0.252 & 0.259 & 0.277 \\
        \bottomrule
    \end{tabular*}
\end{table}

\section{Feature labelling and audited gallery}
\label{app:autointerp}
\label{app:gallery}

\begin{figure}[t]
    \centering
    \includegraphics[width=\linewidth]{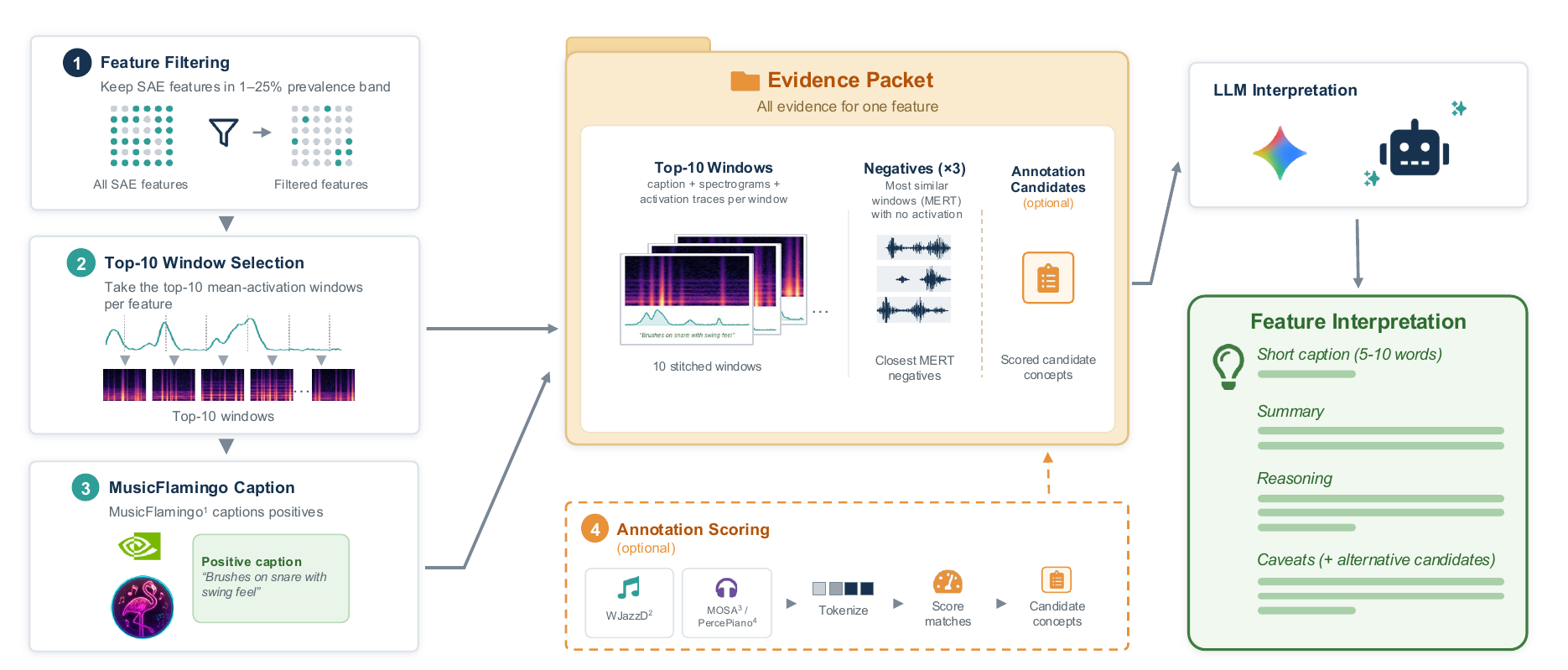}
    \caption{The automated feature-labelling pipeline. Retained features are summarized by an evidence packet (ten strongest-activating windows with captions, mel spectrograms, and activation traces; stitched audio; three near-miss contrast windows; optional scored annotation candidates), which a language model turns into a label with summary, reasoning, and caveats.}
    \label{fig:autointerp-pipeline}
\end{figure}

Figure~\ref{fig:autointerp-pipeline} summarizes the pipeline behind the automated labels of \S\ref{sec:results-gallery}. It runs over the retained band of each model (Table~\ref{tab:prevalence}): between $1{,}108$ and $1{,}575$ features per MusicGen model and between $1{,}180$ and $1{,}203$ per Magenta RealTime~2 model. For each retained feature we select the ten $10$\,s windows with the highest mean activation and caption each with Music Flamingo \citep{musicflamingo2025}. The captions are assembled into an evidence packet together with each window's mel spectrogram, the feature's activation trace over the window, stitched audio of the ten windows, and three contrast windows: the nearest windows by MERT similarity on which the feature does not fire. The contrast windows force the label to name what separates firing from non-firing audio, rather than describe whatever else the top windows have in common. A language model reads the packet and returns a short label (5--10 words), a summary, its reasoning, and caveats naming alternative interpretations; label support is then scored against the same ten clips.

\paragraph{External annotation scoring.} Where an expert-annotated corpus overlaps a training corpus, the evidence packet is extended with a closed-world concept scorer. The sources differ in granularity: MOSA \citep{huang2024mosa} for Classical and the Weimar Jazz Database \citep{pfleiderer2017jazzomat} for Jazz provide note-level annotations, whereas PercePiano \citep{park2024percepiano} provides expert perceptual ratings for 4-, 8-, and 16-bar Classical performance segments. We map both annotation types to candidate concepts spanning articulation, chord-tone degrees, dynamics, pedaling, and phrase position, and score how strongly the associated windows overlap the feature's activations. The scored candidates enter the packet as supporting evidence rather than as labels: the overlap is correlational, restricted to the annotated corpus's vocabulary, and inherits the recording-level confounds of the annotated recordings, so we use it to corroborate or challenge a proposed label, not to assign one.

More labelled features can be browsed in the feature explorer on the project page. This appendix keeps only the $z_j$ features needed to read the main text.

\paragraph{Curated $z_j$ features.} Tables~\ref{tab:gallery-zj} and~\ref{tab:gallery-zj-pop} list variation-branch features, with one top-activating spectrogram per feature. The rows marked \emph{(featured)} are the three main-text gallery features of Figure~\ref{fig:gallery}, one per corpus and spanning both backbones. The other rows show each feature's maximally activating window and the automated label released with the models; they were chosen to cover timing, dynamics, articulation, vibrato, and vocal delivery.

\begin{table}[tbp]
    \centering
    \caption{$z_j$ feature gallery: Classical and Jazz (Pop Covers continues in Table~\ref{tab:gallery-zj-pop}). Each row shows a top-activating 10\,s spectrogram and the feature's label.}
    \label{tab:gallery-zj}
    \footnotesize
    \setlength{\tabcolsep}{3pt}
    \renewcommand{\arraystretch}{1.05}
    \begin{tabular}{@{}l c p{0.49\linewidth}@{}}
        \toprule
        Feature & Top-activating spectrogram & Feature label \\
        \midrule
        \multicolumn{3}{@{}l}{\textbf{Classical}} \\
        \cmidrule(l){1-3}
        \texttt{f40527} (featured) & \raisebox{-0.9\height}{\includegraphics[width=0.32\linewidth]{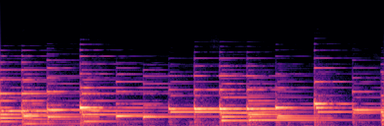}}
            & \emph{slow, sustained passages with exceptionally soft attacks.} Magenta RealTime~2 model. Names attack and phrasing microstructure, the score-bound variation axis of this corpus. \\
        \texttt{f51144}            & \raisebox{-0.9\height}{\includegraphics[width=0.32\linewidth]{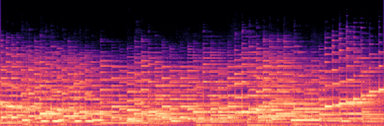}}
            & \emph{expressive piano playing with rubato and dynamic swells.} MusicGen. \\
        \texttt{f44719}            & \raisebox{-0.9\height}{\includegraphics[width=0.32\linewidth]{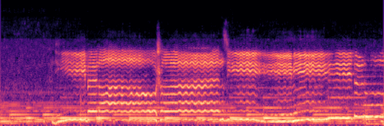}}
            & \emph{sustained resonant legato phrasing with expressive dynamic contours.} MusicGen. \\
        \texttt{f38827}            & \raisebox{-0.9\height}{\includegraphics[width=0.32\linewidth]{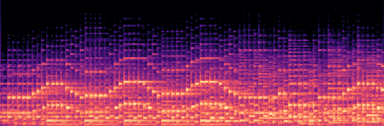}}
            & \emph{highly articulated rapid solo piano note attacks.} Magenta RealTime~2. \\
        \texttt{f37966}            & \raisebox{-0.9\height}{\includegraphics[width=0.32\linewidth]{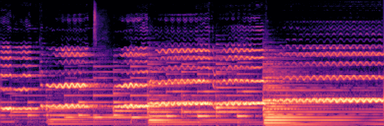}}
            & \emph{vibrato cycles on sustained classical solo notes.} Magenta RealTime~2. \\
        \midrule
        \multicolumn{3}{@{}l}{\textbf{Jazz}} \\
        \cmidrule(l){1-3}
        \texttt{f49321} (featured) & \raisebox{-0.9\height}{\includegraphics[width=0.32\linewidth]{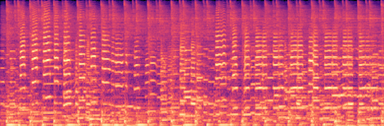}}
            & \emph{bright jazz trumpet solos in the upper register.} Names the lead voice and register of a solo chorus rather than the tune being played. \\
        \texttt{f56267}            & \raisebox{-0.9\height}{\includegraphics[width=0.32\linewidth]{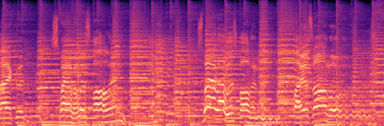}}
            & \emph{jazz swing vocal delivery with syncopated phrasing.} Magenta RealTime~2. \\
        \texttt{f63709}            & \raisebox{-0.9\height}{\includegraphics[width=0.32\linewidth]{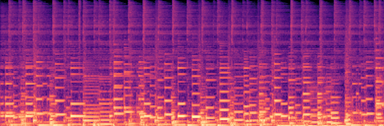}}
            & \emph{medium-tempo swing rhythm with swung eighth notes.} MusicGen. \\
        \texttt{f43504}            & \raisebox{-0.9\height}{\includegraphics[width=0.32\linewidth]{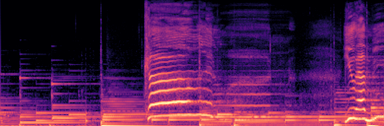}}
            & \emph{intimate, slow-tempo vocal phrasing in jazz ballads.} MusicGen. \\
        \texttt{f58702}            & \raisebox{-0.9\height}{\includegraphics[width=0.32\linewidth]{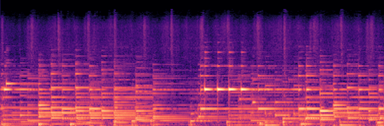}}
            & \emph{brushed drums accompanying a slow swing jazz ballad.} Magenta RealTime~2. \\
        \bottomrule
    \end{tabular}
\end{table}

\begin{table}[tbp]
    \centering
    \caption{$z_j$ feature gallery, continued: Pop Covers.}
    \label{tab:gallery-zj-pop}
    \footnotesize
    \setlength{\tabcolsep}{3pt}
    \renewcommand{\arraystretch}{1.05}
    \begin{tabular}{@{}l c p{0.49\linewidth}@{}}
        \toprule
        Feature & Top-activating spectrogram & Feature label \\
        \midrule
        \multicolumn{3}{@{}l}{\textbf{Pop Covers}} \\
        \cmidrule(l){1-3}
        \texttt{f42263} (featured) & \raisebox{-0.9\height}{\includegraphics[width=0.32\linewidth]{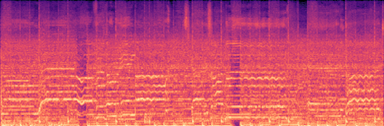}}
            & \emph{heavily distorted electric guitar power chords.} Magenta RealTime~2 model. Names the arrangement register a cover adopts; also the direction used in the difference-steering case study (Appendix~\ref{app:difference-steering}). \\
        \texttt{f41856}            & \raisebox{-0.9\height}{\includegraphics[width=0.32\linewidth]{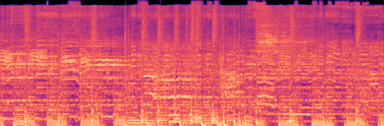}}
            & \emph{high-intensity belted and shouted lead vocals.} MusicGen. \\
        \texttt{f42598}            & \raisebox{-0.9\height}{\includegraphics[width=0.32\linewidth]{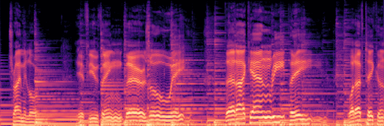}}
            & \emph{accented male chest voice onsets in the mid-register.} Magenta RealTime~2. \\
        \texttt{f61813}            & \raisebox{-0.9\height}{\includegraphics[width=0.32\linewidth]{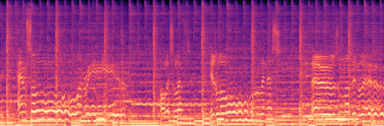}}
            & \emph{expressive pitch vibrato in vocals and electric guitar.} Magenta RealTime~2. \\
        \texttt{f40791}            & \raisebox{-0.9\height}{\includegraphics[width=0.32\linewidth]{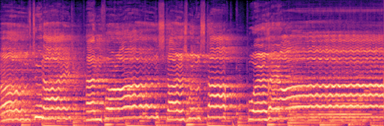}}
            & \emph{resonant traditional male vocals with rich vibrato.} MusicGen. \\
        \bottomrule
    \end{tabular}
\end{table}

\section{Generation-time feature interventions}
\label{app:steering}

Quantitative feature-intervention results referenced in \S\ref{sec:results-steering} are reported below. The benchmark keeps the top tercile of curated source-target pairs by source-target reference-MERT similarity before generation: 8 of 24 pairs on Classical, 4 of 12 on Jazz, and 8 of 24 on Pop Covers. The per-corpus table uses two corpus-level prompts per corpus (80 paired contexts); a three-prompt pooled check appears afterward.

\paragraph{Generation-time intervention.} The intervention is applied during MusicGen continuation rather than by editing a finished waveform. For each ordered direction $A\!\to\!B$, the first 10\,s of the source recording is used as the prompt, MusicGen generates 10\,s, and the generated 0--10\,s crop is scored. During generation we add a unit-norm vector $v$ in MusicGen's 2048-dimensional layer-24 residual space:
\[
    h_{24,t}^{\mathrm{int}}
    \;=\;
    h_{24,t} + \alpha\, c\, v ,
\]
with $\alpha = 1.0$, implementation setting \texttt{steering\_form=replace}, and \texttt{scale\_mode=direction\_raw\_norm}.

\paragraph{Rank-1 feature directions.} For each direction $A\!\to\!B$, we score features by the positive target-local first-10s contrast $s_f = z_{B,0{:}10}[f] - z_{A,0{:}10}[f]$, take the rank-1 feature $f^*$, weight its decoder row by the target first-10s local maximum, and normalize the result. We report DC-SAE $z_j$, DC-SAE $z_i$, vanilla SAE, and a raw residual comparator. The matched-random baseline samples a feature from the same pool, bucket-matched on activation scale and prevalence, and reuses the rank-1 weight and norm.

\paragraph{Metric.} The primary metric is target-margin gain on the generated 0--10\,s crop:
\[
    \mathrm{margin\_gain}(A\!\to\!B) \;=\; (T_{\mathrm{int}} - S_{\mathrm{int}}) - (T_{\mathrm{base}} - S_{\mathrm{base}}) ,
\]
where $T$ and $S$ are MERT cosine similarities of the generated clip to the target $B$ and source $A$ reference crops. Audio-quality gates filter generations that fail duration, silence, clipping, or loudness checks before margin aggregation.

\paragraph{Two-prompt per-corpus table.} The two-prompt aggregation drops the third (more diffuse) prompt per corpus and is the cleaner per-corpus diagnostic. It uses 80 paired contexts. Table~\ref{tab:steering-twoprompt} reports the rank-1 MERT margin gain alongside the matched-random control and the fraction of paired contexts in which each system beats its matched-random twin.

\begin{table}[h]
    \centering
    \caption{Aligned-pair MERT margin gain (rank-1, two prompts per corpus, 80 paired contexts). Higher is better. \emph{Lift} is mean margin gain minus mean matched-random gain. \emph{Beats random} is the fraction of paired contexts in which the system exceeds its matched-random control.}
    \label{tab:steering-twoprompt}
    \small
    \setlength{\tabcolsep}{4pt}
    \begin{tabular}{l l c c c c}
        \toprule
        Corpus & System & Mean margin gain & Lift vs random & Beats random & Target cosine \\
        \midrule
        \multirow{5}{*}{Classical} & DC-SAE $z_j$ rank-1 & $+0.00256$ & $+0.00331$ & $75.0\%$ & $0.92652$ \\
                                   & DC-SAE $z_i$ rank-1 & $+0.00190$ & $+0.00265$ & $62.5\%$ & $0.92735$ \\
                                   & Vanilla rank-1      & $+0.00172$ & $+0.00246$ & $56.2\%$ & $0.92733$ \\
                                   & Residual            & $+0.00151$ & $+0.00225$ & $65.6\%$ & $0.93164$ \\
                                   & Random matched      & $-0.00075$ & $0$        & --       & $0.92791$ \\
        \midrule
        \multirow{5}{*}{Jazz} & DC-SAE $z_j$ rank-1 & $+0.00472$ & $+0.00581$ & $62.5\%$ & $0.81969$ \\
                              & DC-SAE $z_i$ rank-1 & $-0.00113$ & $-0.00003$ & $56.2\%$ & $0.84269$ \\
                              & Vanilla rank-1      & $+0.00223$ & $+0.00333$ & $50.0\%$ & $0.85489$ \\
                              & Residual            & $+0.00500$ & $+0.00610$ & $81.2\%$ & $0.84252$ \\
                              & Random matched      & $-0.00110$ & $0$        & --       & $0.83882$ \\
        \midrule
        \multirow{5}{*}{Pop Covers} & DC-SAE $z_j$ rank-1 & $+0.00565$ & $+0.00444$ & $68.8\%$ & $0.82053$ \\
                                    & DC-SAE $z_i$ rank-1 & $+0.00243$ & $+0.00122$ & $46.9\%$ & $0.82178$ \\
                                    & Vanilla rank-1      & $+0.00320$ & $+0.00199$ & $56.2\%$ & $0.81826$ \\
                                    & Residual            & $+0.01051$ & $+0.00930$ & $78.1\%$ & $0.82363$ \\
                                    & Random matched      & $+0.00121$ & $0$        & --       & $0.82168$ \\
        \bottomrule
    \end{tabular}
\end{table}

Table~\ref{tab:steering-main} condenses the ``beats random'' column of Table~\ref{tab:steering-twoprompt} and separates the interpretable sparse-feature systems from the raw-activation reference. Rank-1 DC-SAE $z_j$ is the strongest interpretable intervention direction on every corpus: pooled over the 80 two-prompt contexts, $z_j$ nearly doubles the vanilla mean margin gain ($+0.00423$ vs $+0.00241$). This is a harder test than probing: the method chooses one feature direction from source-target reference windows, applies it during generation, and asks whether the generated continuation moves toward the target reference relative to a matched-random control. The residual reference shows that the raw layer-24 stream contains still more target-moving information on Jazz and Pop Covers, though not on Classical. Its value is diagnostic rather than explanatory: it tells us that the movement is available in the underlying representation, while the sparse $z_j$ result shows that part of that movement can be captured by a named, auditable feature. All systems are scored on short 10\,s continuations with high source-target similarity, so the ``beats random'' rate is the cleaner summary statistic. Because the aligned pairs are selected by reference-MERT similarity, the margin score also measures movement in the embedding family used for selection; the CLAP check below and the audited examples mitigate but do not remove this.

\begin{table}[t]
    \centering
    \caption{Rank-1 feature-direction interventions: percentage of paired contexts in which each system beats its matched-random control on MERT target-margin gain. Higher is better. Bold marks the per-row best \emph{interpretable sparse-feature} system, underline the second; residual is a non-interpretable raw-activation reference, italicised and excluded from the bolding ranking. Corpus rows and the total use the two-prompt aligned-pair diagnostic; the three-prompt pooled check is Table~\ref{tab:steering-pooled}.}
    \label{tab:steering-main}
    \small
    \setlength{\tabcolsep}{8pt}
    \begin{tabular}{l c c c | c}
        \toprule
        & \multicolumn{3}{c|}{Interpretable (sparse SAE features)} & Reference \\
        \cmidrule(lr){2-4} \cmidrule(lr){5-5}
        Corpus & DC-SAE $z_j$ & DC-SAE $z_i$ & Vanilla SAE & Residual \\
        \midrule
        Classical  & \textbf{75.0\%} & \underline{62.5\%} & 56.2\%             & \textit{65.6\%} \\
        Jazz       & \textbf{62.5\%} & \underline{56.2\%} & 50.0\%             & \textit{81.2\%} \\
        Pop Covers & \textbf{68.8\%} & 46.9\%             & \underline{56.2\%} & \textit{78.1\%} \\
        \midrule
        Total         & \textbf{70.0\%} & \underline{55.0\%} & \underline{55.0\%} & \textit{73.8\%} \\
        \bottomrule
    \end{tabular}
\end{table}

\paragraph{Three-prompt pooled check.} Adding a third, broader prompt per corpus weakens the per-corpus ordering but preserves the pooled result in Table~\ref{tab:steering-pooled}: $z_j$ remains the best interpretable rank-1 direction and matched random stays near zero.

\begin{table}[h]
    \centering
    \caption{Aligned-pair MERT margin gain pooled over all three corpora and three prompts (120 paired contexts).}
    \label{tab:steering-pooled}
    \small
    \setlength{\tabcolsep}{4pt}
    \begin{tabular}{l c c c c}
        \toprule
        System & Mean margin gain & Lift vs random & Beats random & Target cosine \\
        \midrule
        DC-SAE $z_j$ rank-1 & $+0.00300$ & $+0.00301$ & $65.0\%$ & $0.86491$ \\
        DC-SAE $z_i$ rank-1 & $+0.00021$ & $+0.00022$ & $48.3\%$ & $0.86899$ \\
        Vanilla rank-1      & $+0.00169$ & $+0.00169$ & $53.3\%$ & $0.87331$ \\
        Residual            & $+0.00658$ & $+0.00659$ & $72.5\%$ & $0.86683$ \\
        Random matched      & $-0.00001$ & $0$        & --       & $0.86921$ \\
        \bottomrule
    \end{tabular}
\end{table}

\paragraph{CLAP sanity check.} CLAP is secondary because the alignment subset is selected by MERT. Pooled over the same 120 contexts, CLAP places DC-SAE $z_j$ first among reported systems (mean margin gain $+0.00292$; beats random on $68.8\%$ of contexts).

\begin{figure}[t]
    \centering
    \setlength{\tabcolsep}{1pt}
    \renewcommand{\arraystretch}{0.85}
    \begin{tabular}{c@{\hspace{2pt}}cccccc}
        & \footnotesize Source & \footnotesize Target & \footnotesize Unaltered & \footnotesize $z_j$ direction & \footnotesize $z_i$ direction & \footnotesize Vanilla direction \\
        \rotatebox{90}{\makebox[20pt][c]{\tiny Classical}} &
        \includegraphics[width=0.155\linewidth]{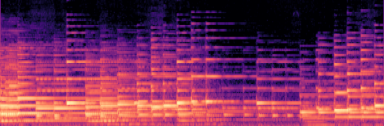} &
        \includegraphics[width=0.155\linewidth]{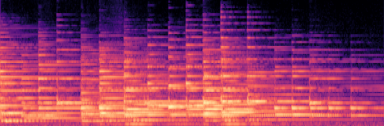} &
        \includegraphics[width=0.155\linewidth]{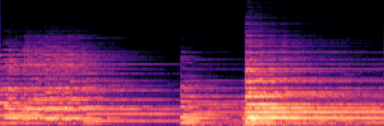} &
        \includegraphics[width=0.155\linewidth]{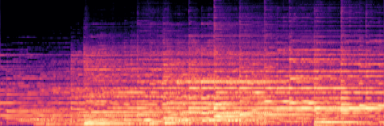} &
        \includegraphics[width=0.155\linewidth]{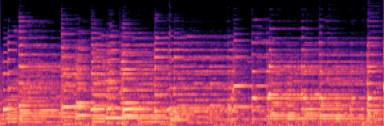} &
        \includegraphics[width=0.155\linewidth]{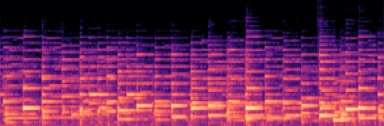} \\
        \rotatebox{90}{\makebox[20pt][c]{\tiny Jazz}} &
        \includegraphics[width=0.155\linewidth]{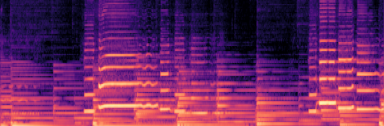} &
        \includegraphics[width=0.155\linewidth]{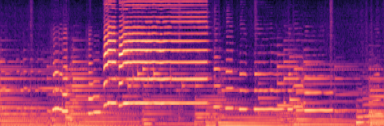} &
        \includegraphics[width=0.155\linewidth]{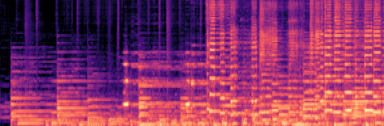} &
        \includegraphics[width=0.155\linewidth]{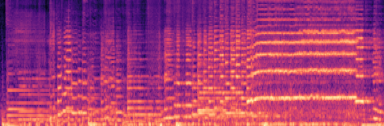} &
        \includegraphics[width=0.155\linewidth]{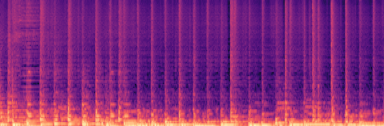} &
        \includegraphics[width=0.155\linewidth]{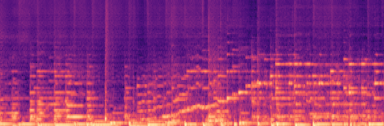} \\
        \rotatebox{90}{\makebox[20pt][c]{\tiny Pop Covers}} &
        \includegraphics[width=0.155\linewidth]{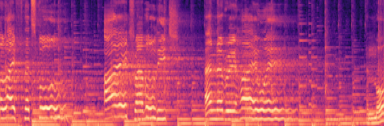} &
        \includegraphics[width=0.155\linewidth]{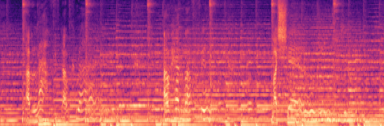} &
        \includegraphics[width=0.155\linewidth]{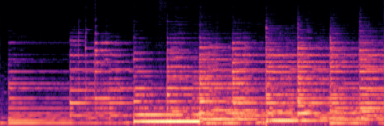} &
        \includegraphics[width=0.155\linewidth]{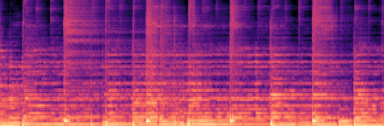} &
        \includegraphics[width=0.155\linewidth]{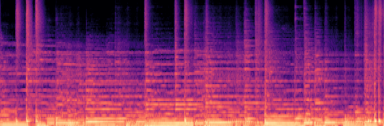} &
        \includegraphics[width=0.155\linewidth]{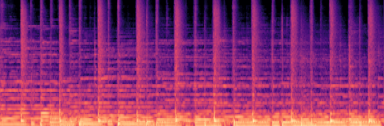} \\
    \end{tabular}
    \caption{Three audited generation-time intervention triples, one per corpus. Columns: source, target, unaltered continuation, and rank-1 generations produced under $z_j$, $z_i$, and vanilla SAE feature directions.}
    \label{fig:steering-triples}
\end{figure}

\paragraph{Vocal-content caveat.} In Pop Covers examples, the intervention mostly changes accompaniment, texture, register, and articulation rather than singer identity or intelligible lyric style.

\subsection{Case study: difference steering}
\label{app:difference-steering}

\begin{figure}[t]
    \centering
    \setlength{\tabcolsep}{1pt}
    \renewcommand{\arraystretch}{0.85}
    \begin{tabular}{c@{\hspace{2pt}}cccc}
        & \footnotesize Source & \footnotesize Acoustic duo & \footnotesize Punk-pop band & \footnotesize Brass band \\
        \rotatebox{90}{\footnotesize Reference} &
        \includegraphics[width=0.215\linewidth]{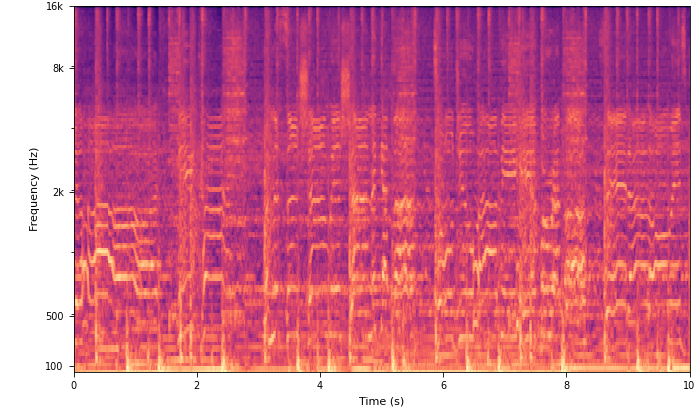} &
        \includegraphics[width=0.215\linewidth]{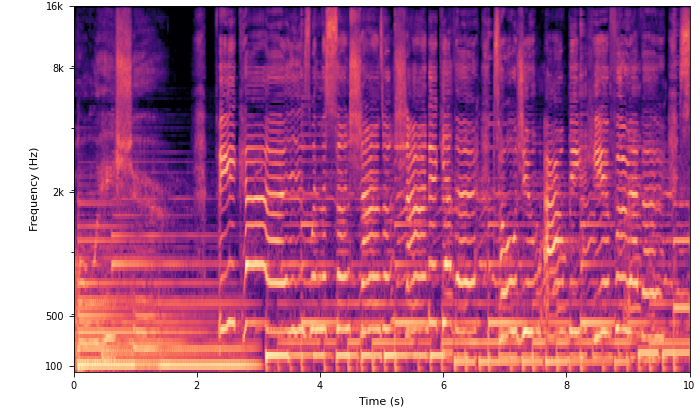} &
        \includegraphics[width=0.215\linewidth]{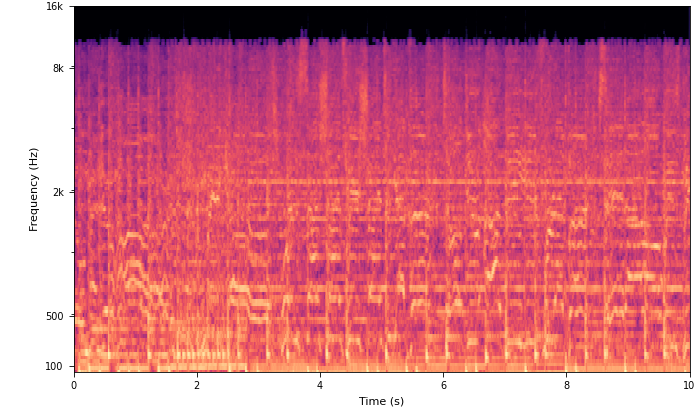} &
        \includegraphics[width=0.215\linewidth]{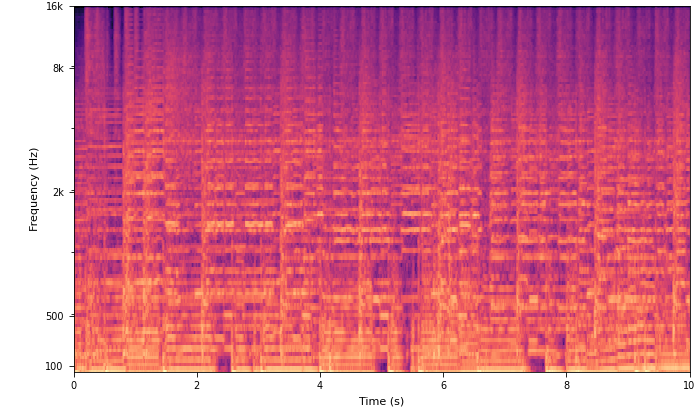} \\
        \rotatebox{90}{\footnotesize Steered} &
        &
        \includegraphics[width=0.215\linewidth]{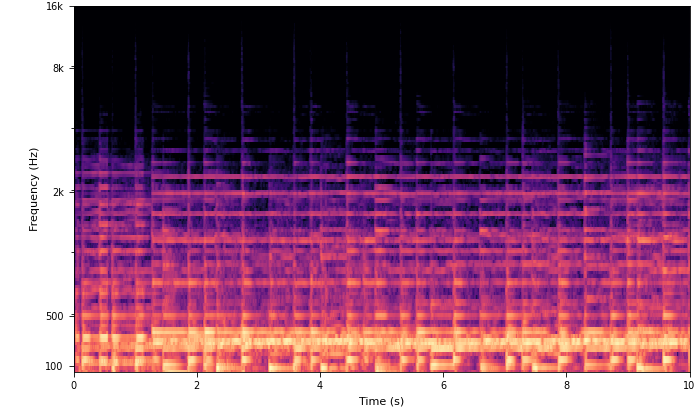} &
        \includegraphics[width=0.215\linewidth]{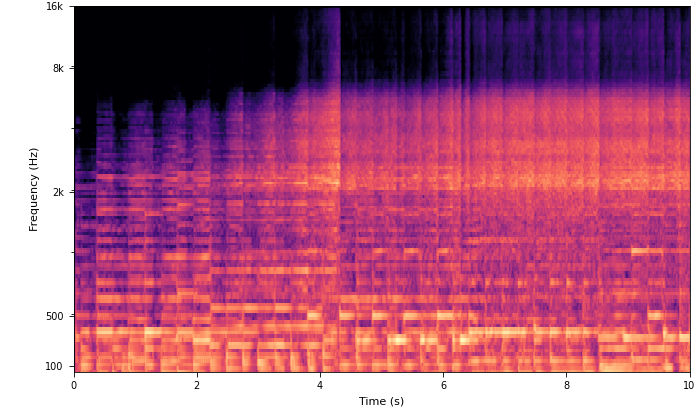} &
        \includegraphics[width=0.215\linewidth]{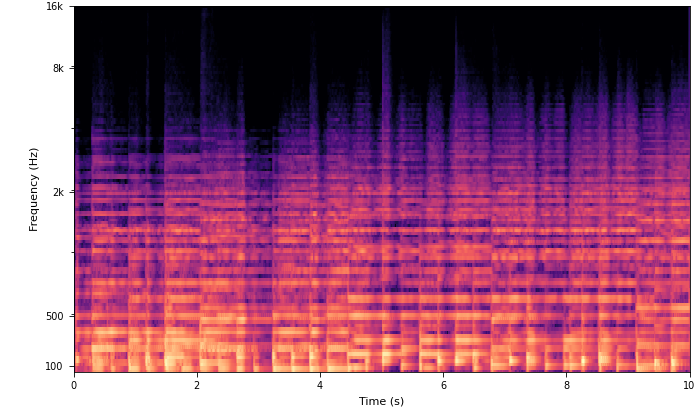} \\
        & & \scriptsize \texttt{f39450} & \scriptsize \texttt{f42263} & \scriptsize \texttt{f56811} \\
    \end{tabular}
    \caption{Difference steering from one source recording toward three cover references. Top row: mel spectrograms of the 10\,s source window and of the three target windows used for feature selection. Bottom row: Magenta RealTime~2 continuations of the source with the selected $z_j$ feature injected, each placed under the target it was steered toward. Every panel is normalized to its own peak, so brightness is comparable within a panel and not across panels.}
    \label{fig:rihanna-case}
\end{figure}

The benchmark above aggregates one source-target direction per pair. This case study holds the source fixed and varies the target, which makes the choice of feature visible. The source is a 10\,s window of a studio pop recording (Rihanna featuring JAY-Z); the three references are cover recordings of the same song by an acoustic vocal-cover duo, a punk-pop band, and a brass band. For each target we mean-pool the Magenta RealTime~2 $z_j$ code over the source window and over the target window, rank retained features by the target-minus-source difference, and inject the decoder direction of the selected feature during a continuation of the source, weighted by that feature's maximum activation on the target window ($\alpha=1$, pure conditional generation from a shared prompt). We report the highest-ranked feature whose audited label names something specific to the target: for two of the three targets the rank-1 feature names a property the source already has (lead vocal presence, drum attacks), so the reported features are rank 1, 2, and 2 by difference. They are \texttt{f39450}, arpeggiated accompaniment in the key of E-flat, for the acoustic duo; \texttt{f42263}, heavily distorted electric guitar power chords, for the punk-pop band, which is the same variation-branch feature shown in Figure~\ref{fig:gallery}; and \texttt{f56811}, bright syncopated brass section hits, for the brass band. Figure~\ref{fig:rihanna-case} shows the four reference windows and the three steered continuations. Each steered panel carries a trace of the property its feature names: evenly spaced attacks over a stable low register for the acoustic direction, sustained broadband energy filling the 3--8~kHz band from about 4~s for the distorted-guitar direction, and repeated sharp transients above a harmonic low-mid band for the brass direction. This is a qualitative single-source example with no matched-random control, so it illustrates the selection procedure rather than measuring it.

\section{Probe methodology}
\label{app:probe-methodology}

Table~\ref{tab:probe-methods} summarizes the five evaluation protocols used in the paper. The work-identity and performer probes use raw balanced logistic regression on representation means. Unseen-work verification and same-recording verification fit no classifier: both score pairs by cosine similarity and read off a per-split threshold. The trained same-recording pair probe, kept for the layer ablation only, uses pair features $[\,|l-r|,\ \langle l,r\rangle,\ \cos(l,r),\ \lVert l-r\rVert_2\,]$ followed by \texttt{StandardScaler} and balanced logistic regression. Raw ridge, raw \texttt{LinearSVC}, and centroid classifiers are retained as artifact-level health checks rather than paper rows.

\paragraph{Windowing and pooling.} Every probe reads non-overlapping 10\,s windows. For the sparse representations a window code is the mean of the window's post-ReLU token activations followed by the branch TopK; the dense baselines are pooled over the same window. The work-identity, unseen-work, and performer probes then average window codes within a recording and work at recording level; both same-recording evaluations operate on window pairs directly.

\begin{table}[h]
    \centering
    \caption{Probe protocols used in the paper.}
    \label{tab:probe-methods}
    \small
    \setlength{\tabcolsep}{3pt}
    \begin{tabular}{@{}p{0.20\linewidth}p{0.35\linewidth}p{0.35\linewidth}@{}}
        \toprule
        Probe & Split / support & Classifier and metric \\
        \midrule
        Work identity & 50 closed-class works per corpus; 5 extra recordings per work held out from SAE training. & Raw balanced logistic regression on recording means; chance $1/50=0.020$. \\
        Unseen-work verification & Held-out benchmark splits whose works are all withheld from SAE training; every unordered recording pair within a split (93--100 recordings over 10 works per split, roughly 400 same-work and 4{,}000 different-work pairs). & Cosine-similarity threshold, no classifier fitted, on $L_2$-normalized recording means; pooled balanced accuracy at the per-split optimal threshold, averaged over validation and test; chance $0.500$. \\
        Same-recording verification & Held-out works; balanced same-recording vs different-recording pairs within the same work, formed from mean-pooled 10\,s window codes. & Cosine-similarity threshold, no classifier fitted; one shared threshold per split at the operating point maximizing balanced accuracy, macro-averaged over works and averaged over val and test; chance $0.500$. Selecting the threshold on the split it is scored on makes these values an upper bound on a fully blind operating point. This is the protocol behind Table~\ref{tab:robustness}(a). \\
        Same recording (trained pair probe) & Same pairs and same splits as the row above. & Standardized balanced logistic regression on pair features; chance $0.500$; macro-averaged over works and val/test splits. Reported only in the layer ablation (Table~\ref{tab:layer-ablation}(b)), not in the main tables. \\
        Performer & Performers with at least three distinct works; grouped work-holdout CV. & Raw balanced logistic regression; performer labels are loaded only at evaluation time from dataset-specific overlays. \\
        \bottomrule
    \end{tabular}
\end{table}

\paragraph{Unseen-work protocol.} Unseen-work verification is evaluated without fitting a classifier. Within each held-out benchmark split, window codes are mean-pooled to one vector per recording and $L_2$-normalized, every unordered pair of recordings in that split is scored by cosine similarity, and a pair is positive when the two recordings share a work. Because the split contains only works held out of DC-SAE training, no work seen during training contributes a pair. A single decision threshold is then chosen on that split at the operating point that maximizes balanced accuracy, and the reported score is the pooled balanced accuracy at that threshold, averaged over the validation and test splits. Selecting the threshold on the same split it is scored on makes these values an upper bound on a fully blind operating point rather than a deployable accuracy, which is how Table~\ref{tab:probes}(b) describes them.

\paragraph{Unseen works with a trained classifier.} Table~\ref{tab:fewshot} repeats the unseen-work test of Table~\ref{tab:probes}(b) with a trained classifier instead of verification. Within each held-out split, whose 10 works are all withheld from SAE training, a balanced logistic regression is fitted on 1, 3, or 5 recordings per work and names the work of the remaining recordings (chance $0.100$). Values are the mean over the three support sizes, 25 random draws of the support recordings, and the validation and test splits. The ordering matches verification: on MusicGen, $z_i$ is best on Classical and Pop Covers and within $0.002$ of the best representation on Jazz; on Magenta RealTime~2 it is best on all three corpora.

\begin{table}[h]
    \centering
    \caption{Unseen-work identification with a few-shot classifier: balanced logistic regression fitted on 1, 3, or 5 recordings of each of the 10 unseen works per split (chance $0.100$; mean over support sizes, 25 draws, and the validation and test splits). Columns as in Table~\ref{tab:probes-residual}; bold best, underline second-best per row.}
    \label{tab:fewshot}
    \footnotesize
    \setlength{\tabcolsep}{4pt}
    \begin{tabular*}{\linewidth}{@{\extracolsep{\fill}} l l c c c c c c c @{}}
        \toprule
        Backbone & Corpus & CLAP & MERT & Residual & Vanilla SAE & $z_i$ & $z_j$ & $[z_i;\,z_j]$ \\
        \midrule
        MusicGen & Classical  & 0.393 & 0.800 & \underline{0.870} & 0.831 & \textbf{0.891} & 0.757 & 0.805 \\
                 & Jazz       & 0.119 & 0.161 & \underline{0.231} & 0.208 & 0.231 & 0.229 & \textbf{0.233} \\
                 & Pop Covers & 0.177 & 0.306 & \underline{0.462} & 0.400 & \textbf{0.526} & 0.401 & 0.437 \\
        \midrule
        MRT2     & Classical  & 0.393 & 0.800 & 0.767 & 0.761 & \textbf{0.931} & 0.760 & \underline{0.839} \\
                 & Jazz       & 0.119 & 0.161 & 0.208 & 0.229 & \textbf{0.247} & 0.221 & \underline{0.241} \\
                 & Pop Covers & 0.177 & 0.306 & 0.388 & 0.341 & \textbf{0.487} & 0.335 & \underline{0.435} \\
        \bottomrule
    \end{tabular*}
\end{table}

The augmented rows in Table~\ref{tab:robustness}(a) apply one deterministic recording-level nuisance recipe per held-out recording: codec roundtrip, EQ, high/low-pass filtering, colored noise, low-frequency hum, and gain shift. This recipe is distinct from the DC-SAE training augmentations, so the augmented rows test held-out recording/channel shift rather than retesting the training positives. Performer labels come from reviewed Classical metadata, an explicit Jazz performer overlay, and a Pop Covers performance-artist proxy; they are never used in training.

\section{Broader impacts and responsible release}
\label{app:broader-impacts}

The positive use case is interpretability: DC-SAE gives researchers a way to inspect how a generative music model separates work identity from performance variation, and it can support musicological audits of genre-, tradition-, and performer-sensitive representation learning. The same capability has possible negative uses. Feature directions that encode performer, timbre, arrangement, or production cues could make style imitation easier, including imitation of copyrighted recordings or protected performer styles, and model-internal decompositions could be overread as authoritative judgments about musical ontology or cultural identity. We mitigate these risks by presenting the model as an empirical lens, not an authority; by excluding raw source audio from the release; by documenting the limits of performer and work metadata; and by releasing artifacts for research reproducibility rather than a deployed music-generation product.



\end{document}